\documentclass[twoside]{article}

\usepackage[preprint]{aistats2026}   

\usepackage[utf8]{inputenc} 
\usepackage[T1]{fontenc}    
\usepackage{hyperref}       
\usepackage{url}            
\usepackage{booktabs}       
\usepackage{multirow}       
\IfFileExists{nicefrac.sty}{\usepackage{nicefrac}}{} 
\usepackage{microtype}      
\IfFileExists{lipsum.sty}{\usepackage{lipsum}}{}     

\usepackage{fancyhdr}       
\usepackage{graphicx}       
\graphicspath{{figures/}}   
\IfFileExists{mdframed.sty}{\usepackage{mdframed}}{} 
\usepackage{xcolor}         

\usepackage{amsfonts}
\usepackage{amssymb}
\usepackage{amsmath}
\usepackage{amsthm}
\usepackage{mathtools}

\usepackage{tikz}
\usetikzlibrary{positioning, arrows.meta, calc, fit, backgrounds, shapes.geometric}
\definecolor{gcol}{RGB}{31,119,180}   
\definecolor{qcol}{RGB}{200,40,40}    

\IfFileExists{algorithm.sty}{\usepackage{algorithm}}{%
  \newenvironment{algorithm*}[1][tb]{\begin{figure*}[#1]\centering\begin{minipage}{0.95\textwidth}\hrule\medskip}{\medskip\hrule\end{minipage}\end{figure*}}%
}

\begin{document}

\runningtitle{Scientifically Informed Generative AI (SIG-AI)}
\runningauthor{Emil Hovad}

\twocolumn[
\aistatstitle{Scientifically Informed Generative AI (SIG-AI) \\[3pt]
\normalsize\textmd{\textit{Embedding Latent Physics in an Autoencoder for Allen--Cahn Phase
Fields}}}
\aistatsauthor{ Emil Hovad }
\aistatsaddress{ DTU Compute, Technical University of Denmark \\
Richard Petersens Plads, Building 324, 2800 Kgs.\ Lyngby, Denmark } ]

\begin{abstract}
Generative AI models such as flow-matching generators produce outputs that appear plausible and
successfully transform noise into data. When used to model physical systems, however, they
typically do not enforce physical constraints; the governing equation is accordingly solved
less accurately than is otherwise achievable. Physics-constrained generation with AI is particularly
valuable when real experimental data can be reasonably modelled by governing equations.

Two potential applications follow: (i) physically-consistent data augmentation, generating
additional samples when experimental data are expensive to collect; and (ii) denoising with inverse
dynamics, recovering the underlying field and the parameters that drive its dynamics from noisy
measurements.

This work first investigates where physics should be placed within a flow-matching generator. Two placements
are natural: \emph{explicit}, a PDE residual on the generated sample (field); and
\emph{implicit}, physics inside the network's latent space, which can be executed in parallel
with the simulation-free flow-matching loss.

The explicit route corresponds to the physics-informed neural network approach, which evaluates
a PDE residual on the generated sample as an additional loss. Computing this residual at every
training step requires integrating the full flow-ODE to produce the sample, which is
incompatible with the simulation-free training of flow-matching; the implicit route is
therefore adopted.

Three designs for the implicit implementation are proposed, namely \emph{Reparameterisation},
\emph{Simulated latent}, and \emph{Learned latent}. \emph{Reparameterisation:} either the final
field is predicted directly and the velocity
derived from it via the generation-time variable, or the velocity is predicted and the final
field recovered by the same reparameterisation. The consistency loss then acts on the predicted
field with no in-network solver, approximating the explicit loss on the generated sample
without its simulation cost. \emph{Simulated latent:} a frozen differentiable solver, the
Stability-Aware Frozen-Euler (SAFE) operator, runs in the forward pass, advancing a
network-predicted initial condition into a physically-consistent field that is fused
\emph{late} --- concatenated with the top-decoder feature map just before the final
read-out --- as a corrective helper. \emph{Learned latent:} no solver; the network learns to predict the physical field in the
latent space itself, with the same loss driving it toward physical consistency. Across all three, the consistency loss advances a trajectory's own initial condition
under SAFE and compares it against the trajectory's later states, requiring no clean-field
target. Five configurations $a$--$e$ (baseline, output-consistency loss alone,
helper plus IC anchor, full stack, learned trajectory) are trained, crossed with two output
parameterisations ($v$, $\hat X_1$): 10 models in total, 20 seeds per model. Relative to
the velocity baseline, the full stack reduces mean generation-N1 error by $91\%$ with
$10.8\%$ higher held-out flow-matching loss and $\sim\!9\%$ greater inference time; the
loss-only model achieves an $85\%$ N1 reduction.

\end{abstract}


\section{Introduction}
\label{sec:intro}

Phase field models are among the most widely used frameworks for describing phase transitions and
interfacial evolution in materials science \cite{Chen2002phase,
boettingerPhaseFieldSimulationSolidification2002}. The Allen--Cahn
equation~\cite{allen1979microscopic} in particular describes the curvature-driven motion of phase
boundaries.

This work is inspired by the emerging fields of Scientific Machine Learning
(SciML)~\cite{raissiPhysicsInformedDeep2017, raissiPhysicsInformedDeep2017a, raissi2019physics,
karniadakis2021physics, luDeepONetLearningNonlinear2021}, with the wider field surveyed in the
textbook of Brunton and Kutz~\cite{bruntonDataDrivenScienceEngineering2019}. The focus here is on
the one-dimensional Allen--Cahn equation as a tractable test case for a different way of injecting
physics into a generative / denoising model of spatiotemporal fields; the contribution is the
architecture, loss and training design rather than the choice of equation. The problem setup follows
the scientific-machine-learning tutorial of Li et al.\ \cite{liTutorialsPhysicsinformedMachine2024},
which shows how physics-informed neural networks~\cite{raissi2019physics} and deep operator
networks~\cite{luDeepONetLearningNonlinear2021} solve the 1-D Allen--Cahn equation; to that setting
a generative model is added that is physically informed, called Scientifically Informed
Generative AI (SIG-AI).

The approach taken builds on powerful Generative AI techniques, in particular
diffusion models \cite{sohl2015deep, ho2020denoising, song2021score}. Diffusion models rely on
stochastic differential equations and require many sampling steps. A simplification of diffusion
models, Flow Matching (FM), offers fast training thanks to its deterministic ordinary differential
equation and its simulation-free training objective~\cite{lipman2023flow}. FM learns a velocity
field that defines a flow transporting samples from a source distribution (Gaussian noise) to the
data distribution (in our case, 1-D time-dependent Allen--Cahn simulations). The same objective is
reached from other angles by stochastic interpolants~\cite{albergo2023stochastic} and by rectified
flow~\cite{liu2022flow}, and is summarised clearly in~\cite{lipman2024flow,
holderrieth2026introductionflowmatchingdiffusion}. Flow matching is already well established in video
generation, inspiring models such as Pyramidal Flow Matching \cite{jin2024pyramidal}, Sora
\cite{videoworldsimulators2024} and Meta Movie Gen \cite{polyak2025movie}, and within science it has likewise
achieved success in predicting 3D protein structures \cite{huguet2024sequence} and in robotic
control \cite{chi2024diffusion}. These large-scale video generators, such as Sora and Meta Movie
Gen, typically run their flow not in pixel space but in a compressed \emph{latent} space produced by
a variational autoencoder (VAE)~\cite{kingmaAutoEncodingVariationalBayes2013}, then decode it back
to video.

SIG-AI follows the same latent-space philosophy of the large-scale video generators, but makes that
latent \emph{physical}: it is the \emph{initial condition} --- a single line at the field's full
spatial resolution, not the small, down-sampled VAE code those models decode from --- which a
\emph{frozen} physics
operator, the Stability-Aware Frozen-Euler autoencoder
(SAFE)~\cite{hovad2026stabilityawarefrozeneulerautoencoder}, rolls forward in \emph{time} into the
full, dynamically-consistent space--time field, fused into the \emph{last} part of the network to
make its output more physically correct. Crucially, the temporal dynamics are never \emph{learned}
sequentially --- no RNN/LSTM, no autoregressive frame-by-frame prediction: following the SAFE
construction~\cite{hovad2026stabilityawarefrozeneulerautoencoder}, the physics comes from the frozen
operator and the whole ``video'' is generated \emph{jointly} in one flow, uncommon for temporal
physics. The built field is itself a physics prediction, one that the generated output closely tracks.

Scientific machine learning and generative AI are both young fields, so work combining them ---
physics-informed generative models --- remains sparse; the closest, Physics-Based Flow
Matching~\cite{baldanPhysicsVsDistributions2026}, reads its physics residual from a flow roll-out
during training, whereas SIG-AI keeps the simulation-free flow-matching loss of the original
formulation~\cite{lipman2023flow} untouched.

\paragraph{Our contributions.}
SIG-AI takes the physics \emph{out of the loss and into the forward pass} while keeping the
flow-matching loss simulation-free --- it builds the field with a frozen solver rather than
penalising a freely-predicted one, unlike PINN-style approaches such as Physics-Based Flow
Matching~\cite{baldanPhysicsVsDistributions2026}. Three implicit designs result, compared under
both flow-matching heads:
\begin{itemize}
  \item \textbf{Reparameterisation} --- an endpoint reparameterisation lets the self-supervised
  SAFE roll loss act on the predicted field ($\hat X_1$) rather than a bare velocity; no
  in-network solver. Closest to the explicit route while remaining simulation-free.
  \item \textbf{Simulated latent} --- a bottleneck IC head emits $f_0$, anchored to the input's
  first line by a light auxiliary MSE; the frozen Stability-Aware Frozen-Euler (SAFE)
  operator~\cite{hovad2026stabilityawarefrozeneulerautoencoder}, a zero-parameter
  differentiable Allen--Cahn stepper, rolls $f_0$ into a full physical field concatenated near
  the decoder output as physics channels, with the roll loss and the IC anchor on top --- the
  full stack.
  \item \textbf{Learned latent} --- the network predicts a latent trajectory from the
  bottleneck, with the roll loss nudging it toward physical consistency; no in-network solver.
  \item \textbf{N1} --- an independent implicit-Newton physical-consistency metric the model
  never trains on.
  \item \textbf{Seed-matched replication (design of experiment).} Two flow-matching heads
  (\emph{reparam} and \emph{velocity}) $\times$ five variant configurations per head $=$ 10 models;
  each model is retrained for the same 20 seeds (200 runs in total). The five variants within a
  given head share the same U-Net backbone, FiLM conditioning on $(t, \varepsilon)$, IC head, and
  frozen SAFE operator; they differ only in which switches of Table~\ref{tab:variants} are on.
  Every variant-vs-baseline claim is a paired $t$-test with the seed as a blocking variable, so
  the \emph{per-seed} difference is the unit of inference. This absorbs between-seed variance
  (large for flow-matching models) and lets $n{=}20$ reach $p{<}10^{-4}$ on the headline
  comparisons.
\end{itemize}

\section{Data}
\label{sec:data}

\begin{table*}[!tp]
\centering
\small
\caption{\textbf{Data-generation and evaluation sizes} (details in \S\ref{subsec:data}). Top:
trajectory pools; middle: grid and PDE parameters; bottom: the generation-N1 evaluation.}
\label{tab:data-gen}
\begin{tabular}{ll}
\toprule
Symbol                             & Value                                            \\
\midrule
\multicolumn{2}{l}{\emph{Trajectory pools (train/val/test) used for the flow-matching loss}}                     \\
seed                               & 80085                                         \\
ntrain                             & 64\,000 trajectories                             \\
nval                               & 8\,000 trajectories                              \\
ntest                              & 8\,000 trajectories                              \\
\midrule
\multicolumn{2}{l}{\emph{Physical grid and PDE parameters}}                             \\
M (time-axis grid)                 & 128                                              \\
N (space-axis grid)                & 128                                              \\
$\varepsilon$ (interfacial width)  & Uniform(0.05, 0.20) per trajectory              \\
$\tau_{\mathrm{final}}$                            & 0.1                                              \\
$N_{\mathrm{sub}}$ (SAFE sub-steps / line; sets stability) & 8                                    \\
$K$ (SAFE roll depth; of $M{-}1{=}127$)            & 127 (full field)                                               \\
\midrule
\multicolumn{2}{l}{\emph{Physical-consistency evaluation (generation-N1)}}              \\
generations scored by N1, per seed (shared across variants) & 128 \\
generations scored by N1, total (over 20 seeds)     & 2\,560 \\
\bottomrule
\end{tabular}
\end{table*}

Section~\ref{subsec:testbed} introduces the one-dimensional Allen--Cahn equation as the test PDE;
Section~\ref{subsec:data} describes how $n_{\mathrm{data}}$ trajectories are generated by an
implicit finite-difference solver and partitioned into train, validation, and test splits.
\subsection{The 1-D Allen--Cahn benchmark}
\label{subsec:testbed}

The one-dimensional Allen--Cahn equation is used as the test PDE, following the setup of Li et
al.~\cite{liTutorialsPhysicsinformedMachine2024}, who demonstrate physics-informed neural networks
and deep operator networks solving the same equation. The governing equation is
\begin{equation}
  \begin{gathered}
    \partial_{\tau} X \;=\; \partial_{xx} X \;+\; \frac{X - X^{3}}{\varepsilon^{2}}, \\[3pt]
    (\tau, x) \in [0, \tau_{\mathrm{final}}] \times [-1, 1],
  \end{gathered}
  \label{eq:allen-cahn}
\end{equation}
where $\tau$ is the \emph{physical time} and $\varepsilon$ the interfacial width. A trajectory is a
function $X(\tau, x)$ discretised on an $M\!\times\!N$ grid ($M$ samples along $\tau$, $N$ along
$x$). Section~\ref{subsec:data} describes how the dataset is generated from
Eq.~(\ref{eq:allen-cahn}) and partitioned into train, validation, and test splits.

\subsection{Data generation and train/val/test split}
\label{subsec:data}

The data distribution $p_1$ consists of trajectories of Eq.~(\ref{eq:allen-cahn}) on $[0,
\tau_{\mathrm{final}}]\times[-1, 1]$ with $\tau_{\mathrm{final}} = 0.1$ and $\varepsilon$ sampled
uniformly per trajectory from $[0.05, 0.20]$. The per-trajectory $\varepsilon$ is stored alongside
the trajectory tensor and passed to the $\varepsilon$-conditional network. Initial conditions are
sampled from a smooth-IC ensemble: Hermite endpoint values plus a low-order bulk perturbation, with
Neumann boundary conditions. Trajectories are generated by an implicit finite-difference scheme ---
second-order central differences in space and backward Euler in time, with the resulting nonlinear
system solved by Newton's method on a tridiagonal Jacobian --- described in detail in
Appendix~\ref{app:ac-solver}.

\subsubsection{Train/val/test split}
The $80\,000$ generated trajectories are partitioned $64\mathrm{k}/8\mathrm{k}/8\mathrm{k}$ into
train / validation / test with a fixed-seed random shuffle (seed $80085$); the manifest is
cached in \texttt{data/}, so the split is stable across runs and the data-generation parameters
are summarised in Table~\ref{tab:data-gen}.

\section{Method}
\label{sec:method}

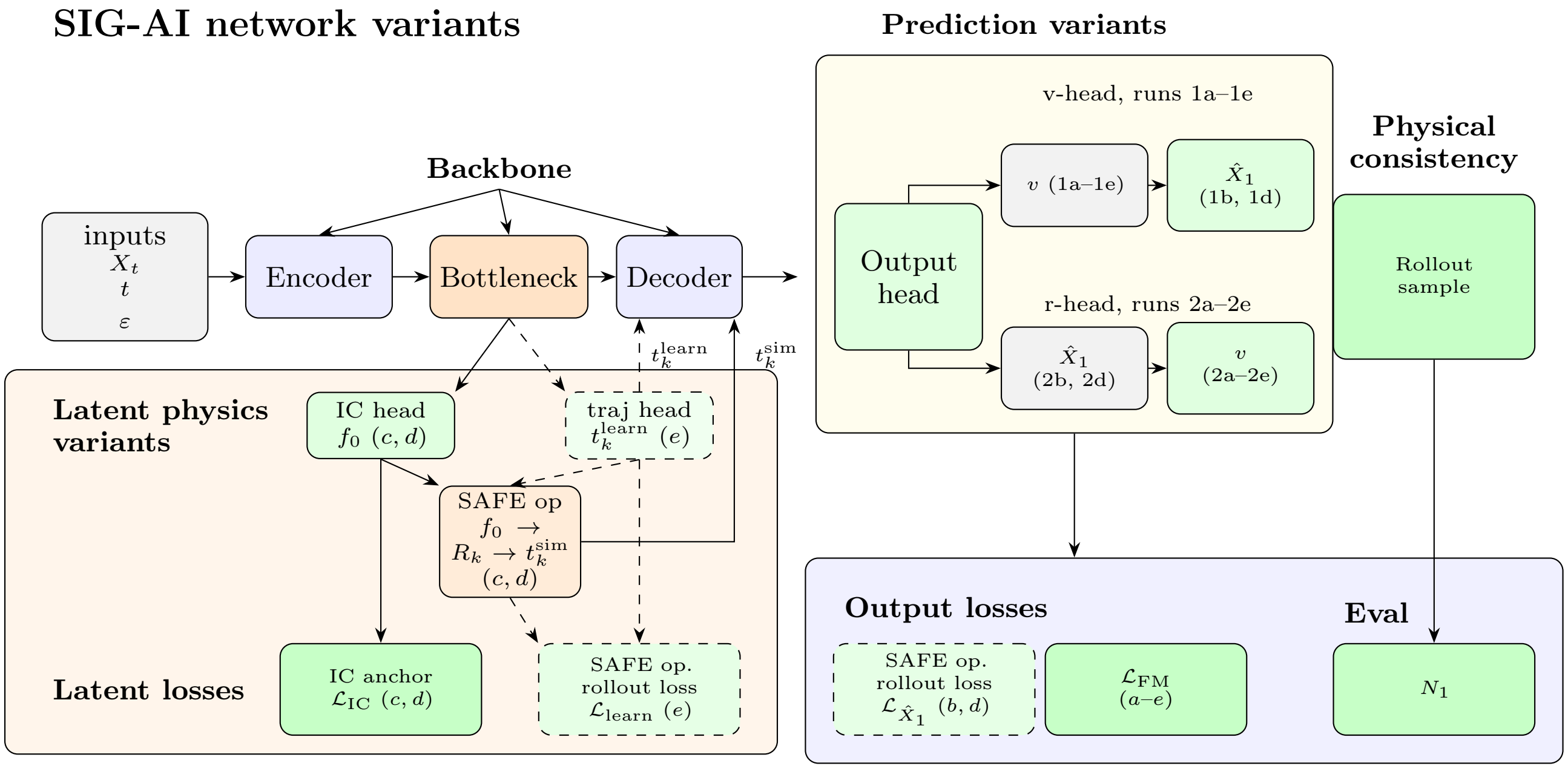
\begin{figure*}[!tp]
\noindent
\begin{tikzpicture}[
  font=\small, >=Stealth,
  box/.style      ={draw, rounded corners, align=center, inner sep=3pt,
                    minimum height=9mm, minimum width=16mm, font=\small},
  block/.style    ={box, fill=blue!8},
  bn/.style       ={box, fill=orange!22},
  phys/.style     ={box, fill=green!12},
  io/.style       ={box, fill=black!5},
  ls/.style       ={box, fill=green!22, minimum width=22mm, minimum height=10mm},
  physopt/.style  ={phys, dashed, fill=green!6},
  lsopt/.style    ={ls, dashed, fill=green!10},
  plbl/.style     ={font=\footnotesize, anchor=west},
]

  \node[io, text width=16mm, minimum height=14mm] (xt) {inputs\\\scriptsize $X_t$\\\scriptsize $t$\\\scriptsize $\varepsilon$};
  \node[font=\large\bfseries, anchor=south west] at ([yshift=18mm]xt.north west) {SIG-AI network variants};
  \node[block, right=4mm of xt]    (enc)   {Encoder};
  \node[bn,    right=4mm of enc]   (bn)    {Bottleneck};
  \node[block, right=3mm of bn, minimum width=13mm]   (dec)   {Decoder};
  \node[font=\footnotesize\bfseries, anchor=south]
        at ($(enc.north)!0.5!(dec.north) + (0, 5mm)$) (bblbl) {Backbone};
  \draw[->] (bblbl.south) -- (enc.north);
  \draw[->] (bblbl.south) -- (bn.north);
  \draw[->] (bblbl.south) -- (dec.north);
  \node[phys,  right=10mm of dec, yshift=0mm, text width=14mm, minimum height=16mm] (rep)
        {Output head};
  \node[io, text width=12mm, font=\tiny, align=center] (vout) at ($(rep.east) + (10mm,  10mm)$) {$v$ (1a--1e)};
  \node[phys, right=2mm of vout, text width=10mm, minimum height=10mm, font=\tiny, align=center] (vrep)
        {$\hat X_1$ (1b, 1d)};
  \node[io, text width=12mm, font=\tiny, align=center] (xh) at ($(rep.east) + (10mm, -10mm)$) {$\hat X_1$ (2b, 2d)};
  \node[phys, right=2mm of xh, text width=10mm, minimum height=10mm, font=\tiny, align=center] (rrep)
        {$v$ (2a--2e)};
  \node[font=\scriptsize, above=3mm of vout, xshift=+8mm] (vlbl) {v-head, runs 1a--1e};
  \node[font=\scriptsize, above=0mm of xh,   xshift=+8mm] (xhlbl) {r-head, runs 2a--2e};
  \draw[->] (xt)  -- (enc);
  \draw[->] (enc) -- (bn);
  \draw[->] (bn)  -- (dec);
  \draw[->] (dec.east) -- ++(right:6mm);
  \draw[->] (rep.north) |- (vout.west);
  \draw[->] (vout) -- (vrep);
  \draw[->] (rep.south) |- (xh.west);
  \draw[->] (xh)   -- (rrep);

  \node[phys, below=8mm of bn.south, anchor=north, xshift=-14mm,
        text width=14mm, minimum height=7mm, font=\scriptsize] (f0)
        {IC head\\$f_0$ ($c, d$)};
  \draw[->] (bn.south) -- (f0.north east);
  \node[phys, dashed, fill=green!6, right=12mm of f0.east, anchor=west,
        text width=14mm, minimum height=7mm, font=\scriptsize] (tj)
        {traj head\\$t_k^{\mathrm{learn}}$ ($e$)};
  \draw[->, dashed] (bn.south) -- (tj.north west);
  \node[font=\scriptsize, draw, rounded corners, fill=orange!15, inner sep=2pt,
        at={($(f0.south)!0.5!(tj.south) + (0,-9mm)$)},
        text width=14mm, minimum height=6mm, align=center] (safeop)
        {SAFE op\\$f_0 \to R_k \to t_k^{\mathrm{sim}}$ ($c, d$)};
  \draw[->] (f0.south) -- (safeop.north west);

  \coordinate (lossrow) at ([yshift=-10mm]safeop.south);
  \coordinate (safebox_lpad) at (xt.west |- f0);
  \node[font=\footnotesize\bfseries, anchor=west, align=left] (safelbl)
        at (safebox_lpad |- f0) {Latent physics\\variants};
  \node[ls, text width=14mm, font=\tiny, align=center] (lic) at (lossrow -| f0) {IC anchor\\$\mathcal{L}_{\mathrm{IC}}$ ($c, d$)};
  \node[lsopt, text width=14mm, font=\tiny, align=center] (ltj_loss) at (lossrow -| tj) {SAFE op.\\rollout loss\\$\mathcal{L}_{\mathrm{learn}}$ ($e$)};
  \node[font=\footnotesize\bfseries, anchor=west] (llbl_bn)
        at (safebox_lpad |- lic) {Latent losses};
  \draw[->] (f0.south) -- (lic.north);
  \draw[->, dashed] (tj.south) -- (ltj_loss.north);
  \draw[->, dashed] (tj.south) -- (safeop.north);
  \draw[->, dashed] (safeop.south) -- (ltj_loss.north west);
  \begin{scope}[on background layer]
    \node[draw, rounded corners, fill=orange!8, inner xsep=4mm, inner ysep=2mm,
          fit=(safelbl) (f0) (safeop) (tj) (lic) (ltj_loss) (llbl_bn) (safebox_lpad)] (safebox) {};
  \end{scope}
  \coordinate (sim_arrow_top) at ([xshift=+6mm]dec.south);
  \draw[->] (safeop.east) -| (sim_arrow_top);
  \coordinate (labels_y) at ($(tj.north)!0.5!(tj.north |- dec.south)$);
  \node[font=\tiny, anchor=west, xshift=+1mm] at (sim_arrow_top |- labels_y) {$t_k^{\mathrm{sim}}$};
  \draw[->, dashed] (tj.north) --
    node[pos=0.5, right, font=\tiny] {$t_k^{\mathrm{learn}}$}
    (tj.north |- dec.south);
  \coordinate (outrow) at ([xshift=+6mm]safebox.east |- lic.north);
  \node[lsopt, anchor=north west, text width=14mm, font=\tiny, align=center] (lxh) at (outrow) {SAFE op.\\rollout loss\\$\mathcal{L}_{\hat X_1}$ ($b, d$)};
  \node[ls, right=1mm of lxh, text width=12mm, font=\tiny, align=center] (lfm) {$\mathcal{L}_{\mathrm{FM}}$ ($a$--$e$)};
  \node[font=\footnotesize\bfseries, anchor=south west]
        at ([yshift=+1mm]lxh.north west) (llbl_out) {Output losses};
  \coordinate (rollout_pos) at ($(vrep.east)!0.5!(rrep.east)$);
  \node[ls, text width=11mm, font=\tiny, align=center, minimum height=18mm, anchor=west] (rollout) at ([xshift=+2mm]rollout_pos) {Rollout\\sample};
  \node[font=\footnotesize\bfseries, anchor=south, align=center] at ([yshift=+1mm]rollout.north) (phys_cons_lbl) {Physical\\consistency};
  \node[ls, text width=10mm, font=\tiny, align=center, anchor=north] (ln1) at (rollout |- lxh.north) {$N_1$};
  \draw[->] (rollout.south) -- (ln1.north);
  \node[font=\footnotesize\bfseries, anchor=south west] at ([yshift=+1mm]ln1.north west) (ln1_eval_lbl) {Eval};
  \begin{scope}[on background layer]
    \node[draw, rounded corners, fill=yellow!8, inner sep=2mm,
          fit=(rep) (vlbl) (vout) (vrep) (xhlbl) (xh) (rrep)] (outblock) {};
  \end{scope}
  \node[font=\footnotesize\bfseries, anchor=south west]
        at ([xshift=+6mm, yshift=+1mm]outblock.north west) (predlbl) {Prediction variants};
  \begin{scope}[on background layer]
    \node[draw, rounded corners, fill=blue!6, inner sep=3mm,
          fit=(llbl_out) (lxh) (lfm) (ln1)] (outbox) {};
  \end{scope}
  \draw[->] (outblock.south) -- (outblock.south |- outbox.north);

\end{tikzpicture}

\caption{The different variants are visualized together, and Table~\ref{tab:variants}
enumerates the ten runs $1a$--$2e$. Two heads ($v$, $\hat X_1$) share the backbone; the
$v$ head has two variants (direct $v$ output, and a reparam variant that yields $\hat X_1$),
while the $r$ head emits $\hat X_1$ directly. The IC head emits $f_0$, the frozen SAFE
operator (orange) rolls it into $t_k^{\mathrm{sim}}$; the latent variants instead predict
$t_k^{\mathrm{learn}}$ directly. Both feed the decoder as physics helpers.
$\mathcal{L}_{\mathrm{FM}}$ always on; $\mathcal{L}_{\hat X_1}$,
$\mathcal{L}_{\mathrm{learn}}$, $\mathcal{L}_{\mathrm{IC}}$ activate per-variant. Each
loss box lists the Table~\ref{tab:variants} runs in which it is active.}
\label{fig:arch}
\end{figure*}

Physics switches (run operator / learn trajectory) are described in \S\ref{subsec:arch} and
enumerated per variant in Table~\ref{tab:variants}.
Noise sampling is described first (\S\ref{subsec:corrupt}); then the SIG-AI architecture
(\S\ref{subsec:arch}), which covers the U-Net backbone, the frozen SAFE operator, and the
flow-matching objective with its endpoint reparameterisation.
\S\ref{subsec:n1} defines the independent N1 physical-consistency metric.
\S\ref{subsec:doe} sets out the evaluation protocol.

\subsection{Noise sampling}
\label{subsec:corrupt}

SIG-AI is trained as a conditional flow-matching generator. From a Gaussian noise sample
$X_0 \sim \mathcal{N}(0, I)$ and a data field $X_1 \sim p_1$ (a solution of
Eq.~(\ref{eq:allen-cahn})) the flow state is formed by the standard linear interpolation
used in conditional flow matching~\cite{lipman2023flow, albergo2023stochastic,
liu2022flow},
\begin{equation}
  X_t \;=\; (1-t)\,X_0 \;+\; t\,X_1, \qquad t \sim \mathcal{U}(0,1),
  \label{eq:corrupt}
\end{equation}
re-randomised at every SGD step. Here $t$ is the \emph{flow time} (not the physical time $\tau$),
a controllable noise level: $X_t$ is the clean field at $t{=}1$, pure noise at $t{=}0$, and a
mixture in between.

\subsection{SIG-AI architecture}
\label{subsec:arch}

The SIG-AI architecture shown in Figure~\ref{fig:arch} is a U-Net with inputs $X_t$ (the
corrupted field, Eq.~\ref{eq:corrupt}), $t$ (the flow time), and the interfacial width
$\varepsilon$ (assumed known).

One part of the \emph{latent physics} is SAFE --- Stability-Aware Frozen
Euler~\cite{hovad2026stabilityawarefrozeneulerautoencoder} --- a frozen, differentiable
explicit solver of Eq.~(\ref{eq:allen-cahn}) (orange): the bottleneck's IC head emits
$f_0$ and SAFE rolls it $K$ steps into $t_k^{\mathrm{sim}}$. An optional IC anchor
$\mathcal{L}_{\mathrm{IC}}$ ties $f_0$ to the input's first line.

A second part is a latent variant which learns to predict the solution
$t_k^{\mathrm{learn}}$ directly instead, with the latent-variant loss
$\mathcal{L}_{\mathrm{learn}}$. Both feed the decoder as physics helpers.

Prediction variants exist as Velocity ($v$) and Reparam ($r$) --- the two output heads
sharing the backbone: the Velocity head has two variants (a direct $v$ output, and a reparam variant
that yields $\hat X_1$), while the Reparam head emits $\hat X_1$ directly. Reparametrising keeps the flow-matching loss
$\mathcal{L}_{\mathrm{FM}}$ intact while making the output physically consistent during
generation via the self-consistency loss $\mathcal{L}_{\hat X_1}$
(App.~\ref{app:reparam-equiv}). All training losses are self-supervised, so the method is
applicable to data where no clean ground truth is available.

In Table~\ref{tab:variants}, the ten variants come from two heads, each with similar
physical configurations ($a$--$e$). The prediction heads and physics configurations are explained in the subsubsections below;
the per-configuration breakdown and greater per-variant schematic details are given in
App.~\ref{app:architecture}.

\begin{table*}[!tp]
\centering\footnotesize
\setlength{\tabcolsep}{2pt}
\caption{\textbf{SIG-AI settings --- the ten trained variants.} Two flow-matching heads (velocity $v$,
reparameterised $r$) crossed with five physics configurations (rows $a$--$e$: baseline,
loss-only, helper plus anchor, full stack, learned trajectory). Row labels combine the
head-group index (1 = velocity, 2 = reparam) and the config letter (shared across heads
to indicate similarity); the leading number is the global run index $1$--$10$. Headlines
\texttt{roll-r} and \texttt{roll-v} in bold. Column semantics in \S\ref{subsec:variants}.}
\label{tab:variants}
\begin{tabular*}{\linewidth}{@{\extracolsep{\fill}} c l c c c c c c c c l @{}}
\toprule
& & \multicolumn{3}{c}{Reparam} & \multicolumn{2}{c}{SAFE activated} & & & & \\
\cmidrule(lr){3-5} \cmidrule(lr){6-7}
& model name & head & learn $\hat X_1$ & $\lambda_{\hat X_1}$ & train & inf & $\lambda_{\mathrm{learn}}$ & $\lambda_{\mathrm{FM}}$ & $\lambda_{\mathrm{IC}}$ & role \\
\midrule
1\;(1a)  & \texttt{base-v}          & $v$        & ---        & 0 & ---        & ---        & 0 & 1 & 0   & baseline \\
2\;(1b)  & \texttt{v-Xhat}          & $v$        & \checkmark & 1 & ---        & ---        & 0 & 1 & 0   & loss on $\hat X_1$ (reparam of $v$) \\
3\;(1c)  & \texttt{safe-ic-v}       & $v$        & ---        & 0 & \checkmark & \checkmark & 0 & 1 & 0.1 & helper + anchor \\
4\;(1d)  & \textbf{\texttt{roll-v}} & $v$        & \checkmark & 1 & \checkmark & \checkmark & 0 & 1 & 0.1 & \textbf{full stack} \\
5\;(1e)  & \texttt{latent-v}        & $v$        & ---        & 0 & ---        & ---        & 1 & 1 & 0   & learn-traj \\
\midrule
6\;(2a)  & \texttt{base-r}          & $\hat X_1$ & ---        & 0 & ---        & ---        & 0 & 1 & 0   & baseline \\
7\;(2b)  & \texttt{r}               & $\hat X_1$ & \checkmark & 1 & ---        & ---        & 0 & 1 & 0   & loss direct on output $\hat X_1$ \\
8\;(2c)  & \texttt{safe-ic-r}       & $\hat X_1$ & ---        & 0 & \checkmark & \checkmark & 0 & 1 & 0.1 & helper + anchor \\
9\;(2d)  & \textbf{\texttt{roll-r}} & $\hat X_1$ & \checkmark & 1 & \checkmark & \checkmark & 0 & 1 & 0.1 & \textbf{full stack} \\
10\;(2e) & \texttt{latent-r}        & $\hat X_1$ & ---        & 0 & ---        & ---        & 1 & 1 & 0   & learn-traj \\
\bottomrule
\end{tabular*}
\end{table*}

\subsection*{Backbone}
\label{subsec:backbone}

The backbone (Fig.~\ref{fig:arch}, top row; shared across all ten variants of
Table~\ref{tab:variants}) is a U-Net over the corrupted input field $X_t$: an encoder, a
bottleneck, and a decoder with skip connections, explained in greater detail in
App.~\ref{app:architecture} where the full network layer specification is given in
Table~\ref{tab:arch}.

\subsection*{Latent physics}
\label{subsec:safe-op}

In Figure~\ref{fig:arch}, the SAFE
operator~\cite{hovad2026stabilityawarefrozeneulerautoencoder} sits in the orange
\emph{Latent-physics} region at the bottom of the architecture. SAFE delivers physical
self-consistency as a \emph{SAFE op.\ rollout} (no physics loss), rolling the predicted
initial condition $f_0$ into a physically consistent trajectory $t_k^{\mathrm{sim}}$
fused into the decoder as physics channels, and as a \emph{SAFE op.\ rollout loss} on
the learned trajectory $t_k^{\mathrm{learn}}$ ($\mathcal{L}_{\mathrm{learn}}$,
Eq.~\ref{eq:latent-loss}) and on the output $\hat X_1$ ($\mathcal{L}_{\hat X_1}$,
\S\ref{subsec:fm-reparam}, in the Output-losses box). Its activation and per-variant
loss weights are listed in Table~\ref{tab:variants}.

The physically self-consistent SAFE path ($f_0 \to R_k \to t_k^{\mathrm{sim}}$): the
bottleneck's IC head emits the predicted initial condition $f_0$, and SAFE rolls $f_0$ step
by step in simulation space ($R_k$) into the physically consistent trajectory
\begin{equation}
  \texttt{phys}[k] \;=\; \mathrm{advance}^{\,k}(f_0;\varepsilon), \qquad 0 \le k \le M{-}1,
  \label{eq:phys}
\end{equation}
which is fused \emph{late} --- concatenated with the top-decoder feature map as an extra
physics channel just before the final read-out --- so the U-Net completes its own
reconstruction and then receives the physics as a corrective helper (details in
App.~\ref{app:architecture}). The
operator itself is a \emph{frozen}, non-trainable finite-difference stepper for
Eq.~(\ref{eq:allen-cahn}) that reuses the data generator's \emph{spatial} discretisation
(the same Neumann Laplacian and grid, Appendix~\ref{app:ac-solver}).

All losses below are elementwise-mean squared errors. For two tensors $A, B$ indexed by a
set $\Omega$ (spatial, temporal, or space--time, with the batch axis always averaged over),
the elementwise-mean squared error is denoted
\begin{equation}
  \mathrm{MSE}(A, B) \;=\; \tfrac{1}{|\Omega|}\sum_{\omega \in \Omega} \bigl(A_\omega - B_\omega\bigr)^2 .
  \label{eq:mse}
\end{equation}

A light physically self-consistent IC anchor ties the predicted initial condition $f_0$ to
the input's own first line,
\begin{equation}
  \mathcal{L}_{\mathrm{IC}} \;=\; \mathrm{MSE}\bigl(f_0,\; X_t[0,\cdot]\bigr).
  \label{eq:ic}
\end{equation}

A closely related alternative to SAFE: the latent variants replace the SAFE roll
with a traj head that predicts the latent trajectory $t_k^{\mathrm{learn}}$ directly from
the bottleneck, learned at training time so that no simulation is needed at inference.
The latent-variant SAFE op.\ rollout loss asks the learned trajectory to be
physically consistent with the SAFE rollout of its own first row,
\begin{equation}
  \mathcal{L}_{\mathrm{learn}} \;=\; \mathrm{MSE}\bigl(\mathrm{SAFEroll}(t_k^{\mathrm{learn}}[0,\cdot]),\; t_k^{\mathrm{learn}}\bigr),
  \label{eq:latent-loss}
\end{equation}
the same structural form as $\mathcal{L}_{\hat X_1}$ (Eq.~\ref{eq:safe-loss}).

The SAFE operator's construction details --- stencil, sub-step stability
($N_{\mathrm{sub}}{=}8$), derivative maps, differentiability, and the match against
a real data line --- are in Appendix~\ref{app:safe-op}.

\subsection*{Flow-matching objective and output heads}
\label{subsec:fm-reparam}

\label{subsec:variants}
The two output heads of Fig.~\ref{fig:arch}'s Prediction-variants region --- velocity
$v$ and reparam $\hat X_1$ --- share the encoder/bottleneck/decoder template with
their own weights, bridged by the parameter-free reparam layer
\begin{equation}
  \hat X_1 \;=\; X_t + (1-t)\,v ,
  \label{eq:inv-reparam}
\end{equation}
with details in App.~\ref{app:reparam-equiv}.

The flow-matching loss trains this output in every variant of Table~\ref{tab:variants}
($\lambda_{\mathrm{FM}}{=}1$),
\begin{equation}
  \mathcal{L}_{\mathrm{FM}}(\theta) \;=\; \mathbb{E}_{t,\,X_0,\,X_1}\,\mathrm{MSE}\bigl(v,\; X_1 - X_0\bigr).
  \label{eq:fm}
\end{equation}
Per-variant $\lambda$ weights, the mutually-exclusive activation of
$\mathcal{L}_{\hat X_1}$ and $\mathcal{L}_{\mathrm{learn}}$, and the
\texttt{base-r} / \texttt{roll-r} / \texttt{latent} breakdown are in
App.~\ref{app:architecture}.
On top of $\mathcal{L}_{\mathrm{FM}}$, the SAFE op.\ rollout loss on $\hat X_1$
starts from $\hat X_1$'s own first line, rolls $K$ steps through the frozen SAFE
operator, and matches against $\hat X_1$'s own later lines,
\begin{equation}
  \mathcal{L}_{\hat X_1} \;=\; \mathrm{MSE}\bigl(\mathrm{SAFEroll}(\hat X_1[0,\cdot]),\; \hat X_1\bigr),
  \label{eq:safe-loss}
\end{equation}
so both sides are the same $\hat X_1$ (no external target). The SAFE roll here is a
separate call from the helper-channel roll in Fig.~\ref{fig:arch}; this one acts on the
decoder's output $\hat X_1[0,\cdot]$.

The total training loss combines the four losses with the per-variant weights of
Table~\ref{tab:variants},
\begin{equation}
  \mathcal{L} \;=\; \lambda_{\mathrm{FM}}\,\mathcal{L}_{\mathrm{FM}} \;+\;
  \lambda_{\hat X_1}\,\mathcal{L}_{\hat X_1} \;+\;
  \lambda_{\mathrm{IC}}\,\mathcal{L}_{\mathrm{IC}} \;+\;
  \lambda_{\mathrm{learn}}\,\mathcal{L}_{\mathrm{learn}} ,
  \label{eq:total-loss}
\end{equation}

\subsection{N1: an independent implicit physics-consistency metric}
\label{subsec:n1}

To decide whether a \emph{generated} field is physically valid --- not merely self-consistent with
the explicit stencil a model was trained on --- an independent check called
\textbf{N1} is introduced. Whereas the SAFE operator (\S\ref{subsec:safe-op}) and its residual use an
\emph{explicit} forward-Euler discretisation, N1 uses the \emph{implicit} backward-Euler scheme of
the data generator (\S\ref{sec:data}; Appendix~\ref{app:ac-solver}). Given a field $\hat X$, its first line $\hat
X[0,\cdot]$ is rolled forward with the implicit Allen--Cahn stepper --- each line solving the
nonlinear backward-Euler update $(u-u_{\mathrm{prev}})/\Delta\tau = \partial_{xx}u +
(u-u^3)/\varepsilon^2$ by Newton--Raphson on a tridiagonal Jacobian --- to obtain a trajectory
$\mathrm{N1roll}(\hat X)$, and the mismatch is reported,
\begin{equation}
  \mathcal{N}_1(\hat X) \;=\; \mathrm{MSE}\bigl(\mathrm{N1roll}(\hat X),\; \hat X\bigr).
  \label{eq:n1}
\end{equation}
Because the implicit Newton--Raphson discretisation is \emph{different} from the explicit stencil
any model trains against, a low $\mathcal{N}_1$ indicates close agreement with the implicit
Allen--Cahn solver on the chosen grid --- consistency that cannot be obtained by matching the
model's own training stencil. The metric is anchored by a one-off empirical reference
(App.~\ref{app:n1-selftest}): rolling a real data trajectory's own first line forward with
$\mathrm{N1roll}$ reproduces the trajectory to $\mathcal{N}_1 \approx 3\times10^{-6}$.
$\mathcal{N}_1$ on fields generated from pure noise is reported as the measure of physical
validity.

\subsection{Evaluation metrics and design of experiments}
\label{subsec:doe}

The SIG-AI architecture of Figure~\ref{fig:arch} is evaluated by scoring the generated
output (right of Fig.~\ref{fig:arch}): all ten variants of Table~\ref{tab:variants} are run
on the held-out test pool of Section~\ref{sec:data} with:
\begin{itemize}
  \item \textbf{FM --- the generative objective.} The flow-matching loss $\lVert v -
  (X_1-X_0)\rVert_2^2$ with $v=(\hat X_1-X_t)/(1-t)$, reported on train, validation and test. This
  measures whether adding SAFE damages the generator.
  \item \textbf{N1 --- physical validity of generations (primary).} The independent implicit metric
  of \S\ref{subsec:n1} (Eq.~\ref{eq:n1}), evaluated on fields \emph{generated from pure noise} by
  integrating the flow ODE $t{=}0\!\to\!1$. This is our headline measure.
\end{itemize}

\paragraph{Fixed noise pool for evaluation.} The generation-N1 is read off $128$ fields generated
from pure noise per seed. The $128$ noise realisations are drawn once and \emph{shared across all
variants} at a given seed, so differences reflect the model, not the noise ---
design-of-experiments \emph{blocking} (the seed-matched paired test of
Appendix~\ref{app:paired} blocks on the initialisation in the same way). Both steps are costly:
generating each field integrates the flow ODE ($20$ Euler steps from noise), and scoring it with
N1 rolls its first line through the \emph{implicit} Newton--Raphson solver over the full $127$
lines ($\times\,4$ substeps). $128$ fields per seed are therefore generated and scored ($2\,560$
over the $20$ seeds) rather than as many as the $8\,000$ real trajectories in the test split.
(N1 is scored on fields \emph{generated from noise}, not on the real test data; the $8\,000$ is
only the size reference.)

\paragraph{Reporting.} Every variant is trained on the same 20 seeds; each
SIG-AI-variant-vs-\texttt{base-v} contrast is a seed-matched \emph{paired} $t$-test joining on the
training seed, which removes the initialisation variance that dominates an unpaired comparison. For
a metric $\mu$ and seed $i$, the per-seed paired difference is $d_i = \mu(\text{variant}_i) -
\mu(\texttt{base-v}_i)$, and the paired statistic is
\begin{equation}
  t \;=\; \frac{\bar d}{s_d/\sqrt{n}}, \qquad \bar d = \frac{1}{n}\sum_{i=1}^{n} d_i ,
  \label{eq:paired-t}
\end{equation}
on $n-1$ degrees of freedom (Appendix~\ref{app:paired}). A negative $t$ means the SAFE variant
improves on \texttt{base-v}; table entries are means over the $n$ finished seeds.

Different architectures are tested based on the two heads ($v$, $\hat X_1$); they share the same
type of encoder/bottleneck/decoder (Figure~\ref{fig:arch}) for the settings in
Table~\ref{tab:variants}.

\section{Results}
\label{sec:experiments}

All ten variants of Table~\ref{tab:variants} are compared against the velocity-head baseline
\texttt{base-v} as seed-matched paired tests over the same 20 seeds
(Appendix~\ref{app:paired}): the held-out flow-matching loss (\S\ref{subsec:fm}) and the
physical consistency of fields \emph{generated from pure noise} (\S\ref{subsec:gen}).

\subsection{The flow-matching objective}
\label{subsec:fm}

Table~\ref{tab:fm} reports the held-out test flow-matching loss, where within the velocity
head adding physics is nearly free: (1c) \texttt{safe-ic-v} and (1e) \texttt{latent-v} are
statistically indistinguishable from (1a) \texttt{base-v} ($p\approx 0.8$), the full stack
(1d) \texttt{roll-v} costs only $+10.8\%$ FM, and the loss-only variant (1b)
\texttt{v-Xhat} costs $+8.8\%$.

The reparam-head variants (2a--2e) have $78$--$96\%$ higher held-out velocity-target MSE
than \texttt{base-v}. The cause of this cross-head gap requires further analysis. Within
the r-head, the physics variants sit within a few percent of (2a) \texttt{base-r}.

FM measures how well the generator learned the data distribution; physical consistency is
measured separately in \S\ref{subsec:gen}.

\begin{table*}[t]
\centering\small
\caption{\textbf{Held-out flow-matching loss} (lower is better). All 10 variants vs the
velocity-head baseline \texttt{base-v}; seed-matched paired $t$-test over $n_s{=}20$ seeds
(df$=$19, two-sided $p$). \emph{output}: $v$ = direct velocity, $\hat X_1$ = endpoint
reparameterisation. \emph{ms/sample}: wall-clock per sample on Apple-Silicon MPS (batch $128$,
$n_o{=}20$ ODE steps, mean of $3$ reps), flow integration only.}
\label{tab:fm}
\begin{tabular}{@{}clccccccc@{}}
\toprule
& paper name & output & FM $\downarrow$ ($\times10^{-2}$) & \% vs \texttt{base-v} & $t$ & $p$ & ms/sample & $n_s,\,n_o$ \\
\midrule
\multicolumn{9}{@{}l}{\emph{Velocity head}} \\
a) & \texttt{base-v}           & $v$        & $2.02\pm0.27$ & ---       & ---    & ---                        & $72.2$          & $20,\,20$ \\
b) & \texttt{v-Xhat}           & $v$        & $2.20\pm0.33$ & $+8.8\%$  & $+5.8$ & $1.3\!\times\!10^{-5}$     & $\mathbf{72.0}$ & $20,\,20$ \\
c) & \texttt{safe-ic-v}        & $v$        & $2.03\pm0.25$ & $+0.3\%$  & $+0.3$ & $0.77$                     & $79.5$          & $20,\,20$ \\
d) & \textbf{\texttt{roll-v}}  & $v$        & $2.24\pm0.32$ & $+10.8\%$ & $+6.8$ & $1.8\!\times\!10^{-6}$     & $78.8$          & $20,\,20$ \\
e) & \texttt{latent-v}         & $v$        & $2.02\pm0.30$ & $-0.2\%$  & $-0.2$ & $0.88$                     & $99.9$          & $20,\,20$ \\
\midrule
\multicolumn{9}{@{}l}{\emph{Reparam head}} \\
a) & \texttt{base-r}           & $\hat X_1$ & $3.61\pm0.43$ & $+78.5\%$ & $+25.9$ & $2.7\!\times\!10^{-16}$   & $72.5$          & $20,\,20$ \\
b) & \texttt{r}                & $\hat X_1$ & $3.84\pm0.49$ & $+89.5\%$ & $+21.2$ & $1.1\!\times\!10^{-14}$   & $72.6$          & $20,\,20$ \\
c) & \texttt{safe-ic-r}        & $\hat X_1$ & $3.70\pm0.50$ & $+82.8\%$ & $+24.2$ & $9.6\!\times\!10^{-16}$   & $78.2$          & $20,\,20$ \\
d) & \textbf{\texttt{roll-r}}  & $\hat X_1$ & $3.97\pm0.42$ & $+96.2\%$ & $+26.4$ & $2.0\!\times\!10^{-16}$   & $77.5$          & $20,\,20$ \\
e) & \texttt{latent-r}         & $\hat X_1$ & $3.60\pm0.40$ & $+77.7\%$ & $+22.4$ & $4.1\!\times\!10^{-15}$   & $97.5$          & $20,\,20$ \\
\bottomrule
\end{tabular}
\end{table*}

\subsection{Physical consistency of the generated fields}
\label{subsec:gen}

Our main result is the physical validity of fields generated from pure noise (integrating the flow
ODE from $t{=}0$ to $1$). It is scored with the \emph{independent} implicit N1 check
(\S\ref{subsec:n1}), whose discretisation the model never trains on. The full-stack \texttt{roll-v} cuts N1 most
($\mathbf{-91\%}$ vs \texttt{base-v}, $t{=}-17.0$, $p<10^{-11}$), with the loss-only
\texttt{v-Xhat} ($\mathbf{-85\%}$) and the reparam full stack \texttt{roll-r} ($\mathbf{-89\%}$)
close behind (Table~\ref{tab:gen}). The four models with an output roll-consistency loss
reduce N1 by approximately $82$--$91\%$ relative to \texttt{base-v}; neither
helper-plus-anchor model shows a significant reduction against the same reference.

\begin{table*}[t]
\centering\small
\caption{\textbf{Generated-field physical consistency} (lower is more physical). All 10
variants vs \texttt{base-v}; paired $t$-test over $n_s{=}20$ seeds. N1: independent
implicit check.}
\label{tab:gen}
\setlength{\tabcolsep}{3pt}
\begin{tabular*}{\linewidth}{@{\extracolsep{\fill}}clcccccccc@{}}
\toprule
& paper name & output & N1 (implicit) & \% vs \texttt{base-v} & $t$ & $p$ & ms/sample & $n_s,\,n_o$ \\
\midrule
\multicolumn{9}{@{}l}{\emph{Velocity head}} \\
a) & \texttt{base-v}          & $v$        & $8.99\!\times\!10^{-2}$          & ---                        & ---              & ---                     & $72.2$          & $20,\,20$ \\
b) & \texttt{v-Xhat}          & $v$        & $1.35\!\times\!10^{-2}$          & $\mathbf{-85\%}$           & $\mathbf{-16.0}$ & $1.8\!\times\!10^{-12}$ & $\mathbf{72.0}$ & $20,\,20$ \\
c) & \texttt{safe-ic-v}       & $v$        & $9.12\!\times\!10^{-2}$          & $+1\%$                     & $+0.1$           & $0.91$                  & $79.5$          & $20,\,20$ \\
d) & \textbf{\texttt{roll-v}} & $v$        & \textit{8.14}$\!\times\!10^{-3}$ & \textit{$\mathbf{-91\%}$}  & $\mathbf{-17.0}$ & $5.8\!\times\!10^{-13}$ & $78.8$          & $20,\,20$ \\
e) & \texttt{latent-v}        & $v$        & $8.22\!\times\!10^{-2}$          & $-9\%$                     & $-1.0$           & $0.35$                  & $99.9$          & $20,\,20$ \\
\midrule
\multicolumn{9}{@{}l}{\emph{Reparam head}} \\
a) & \texttt{base-r}          & $\hat X_1$ & $7.30\!\times\!10^{-2}$          & $-19\%$                    & $-3.2$           & $4.3\!\times\!10^{-3}$  & $72.5$          & $20,\,20$ \\
b) & \texttt{r}               & $\hat X_1$ & $1.66\!\times\!10^{-2}$          & $-82\%$                    & $-13.7$          & $2.8\!\times\!10^{-11}$ & $72.6$          & $20,\,20$ \\
c) & \texttt{safe-ic-r}       & $\hat X_1$ & $7.84\!\times\!10^{-2}$          & $-13\%$                    & $-0.9$           & $0.37$                  & $78.2$          & $20,\,20$ \\
d) & \textbf{\texttt{roll-r}} & $\hat X_1$ & $1.01\!\times\!10^{-2}$          & $\mathbf{-89\%}$           & $\mathbf{-17.0}$ & $5.8\!\times\!10^{-13}$ & $77.5$          & $20,\,20$ \\
e) & \texttt{latent-r}        & $\hat X_1$ & $7.36\!\times\!10^{-2}$          & $-18\%$                    & $-2.1$           & $0.052$                 & $97.5$          & $20,\,20$ \\
\bottomrule
\end{tabular*}
\end{table*}

\section{Discussion, conclusion, and outlook}
\label{sec:discussion}
\label{sec:conclusion}

Our results show that augmenting flow matching with self-supervised physics losses
($\mathcal{L}_{\hat X_1}$, $\mathcal{L}_{\mathrm{IC}}$, and $\mathcal{L}_{\mathrm{learn}}$)
and a late-fusion physics helper gives nearly an order of magnitude better physical consistency
of the generated field, at a modest cost of roughly $10\%$ in held-out flow-matching loss
within the same head and only $\sim\!7$ ms/sample ($\sim\!9\%$) additional inference time
vs \texttt{base-v} (Tables~\ref{tab:fm}, \ref{tab:gen}). Relative to \texttt{base-v}, the
loss-only model reduces mean N1 by $85\%$ and the full stack reduces it by $91\%$. The
advantage is that the network is still trained with the standard simulation-free
flow-matching loss. The disadvantage is that if the physics becomes more complex --- 3D
or a larger spatial domain --- the computational cost of running the solver inside every
forward pass may increase substantially and could make this approach infeasible.

The alternative explored --- the \texttt{latent} variants, which replace the SAFE
rollout with a learned trajectory head on the bottleneck --- is not competitive with
respect to solving the physics more precisely for this problem. Our current implementation uses a two-layer 2D convolutional head over the full
$M\!\times\!N$ trajectory, which is heavier at inference than the 1D SAFE rollout
($\sim\!98$ ms/sample vs $\sim\!78$ ms/sample for the SAFE variants, Table~\ref{tab:gen}),
and it also fails to improve physical consistency: relative to \texttt{base-v},
\texttt{latent-v} and \texttt{latent-r} reduce mean N1 by $9\%$ and $18\%$ respectively
and neither reaches the 5\% significance threshold ($p{=}0.35$ and $p{=}0.052$,
Table~\ref{tab:gen}), compared with $-85\%$ to $-91\%$ for the roll-loss variants. The SAFE variants add only $\sim\!8\%$ inference
time over the baseline, so there is no budget argument for the latent route at this grid
size. The latent arm becomes attractive only when the solver cost dominates (higher
spatial dimension, stiffer physics, longer rollouts), and a lighter, more parameter-efficient
trajectory head would be needed to make it work.
%


A possible explanation is that the physics enters the architecture at two points: the
SAFE-rolled field and its derivatives are fused into the decoder as helper channels, and the
self-supervised SAFE roll loss compares the generated field to its own operator rollout. Both act
without destabilising training, because the flow-matching loss simultaneously anchors the output
to the data distribution.

\subsection*{Acknowledgements}
This work was supported by a research grant (VIL77978) from Villum Fonden.

\section*{AI Use Statement}
In preparing this work generative AI tools (a large language model) were used to assist with
editing prose for readability, with routine \LaTeX{} formatting, and with writing and debugging
code. These tools were \emph{not} used to generate research ideas, to derive or prove
mathematical claims, or to design the method or the experiments; all methodological and
empirical content was conceived and verified by the author, who reviewed all AI-assisted text
and code --- and all experimental results --- and takes full responsibility for the final
content of this work.

\clearpage
\bibliographystyle{unsrt}
\bibliography{references}

@misc{albergo2023stochastic,
  title = {Stochastic {{Interpolants}}: {{A Unifying Framework}} for {{Flows}} and {{Diffusions}}},
  shorttitle = {Stochastic {{Interpolants}}},
  author = {Albergo, Michael S. and Boffi, Nicholas M. and {Vanden-Eijnden}, Eric},
  year = 2023,
  month = nov,
  number = {arXiv:2303.08797},
  eprint = {2303.08797},
  primaryclass = {cs},
  publisher = {arXiv},
  doi = {10.48550/arXiv.2303.08797},
  urldate = {2025-04-23},
  archiveprefix = {arXiv},
  langid = {english}
}

@article{allen1979microscopic,
  title = {A Microscopic Theory for Antiphase Boundary Motion and Its Application to Antiphase Domain Coarsening},
  author = {Allen, S. M. and Cahn, J. W.},
  year = 1979,
  journal = {Acta Metallurgica},
  volume = {27},
  number = {6},
  pages = {1085--1095},
  doi = {10.1016/0001-6160(79)90196-2}
}

@misc{baldanPhysicsVsDistributions2026,
  title = {Physics vs {{Distributions}}: {{Pareto Optimal Flow Matching}} with {{Physics Constraints}}},
  shorttitle = {Physics vs {{Distributions}}},
  author = {Baldan, Giacomo and Liu, Qiang and Guardone, Alberto and Thuerey, Nils},
  year = 2026,
  month = feb,
  number = {arXiv:2506.08604},
  eprint = {2506.08604},
  primaryclass = {cs.LG},
  publisher = {arXiv},
  doi = {10.48550/arXiv.2506.08604},
  urldate = {2026-05-26},
  archiveprefix = {arXiv}
}

@article{boettingerPhaseFieldSimulationSolidification2002,
  title = {Phase-{{Field Simulation}} of {{Solidification}}},
  author = {Boettinger, W. J. and Warren, J. A. and Beckermann, C. and Karma, A.},
  year = 2002,
  month = aug,
  journal = {Annual Review of Materials Research},
  volume = {32},
  number = {Volume 32, 2002},
  pages = {163--194},
  publisher = {Annual Reviews},
  issn = {1531-7331, 1545-4118},
  doi = {10.1146/annurev.matsci.32.101901.155803},
  urldate = {2026-04-08},
  langid = {english}
}

@book{bruntonDataDrivenScienceEngineering2019,
  title = {Data-{{Driven Science}} and {{Engineering}}: {{Machine Learning}}, {{Dynamical Systems}}, and {{Control}}},
  shorttitle = {Data-{{Driven Science}} and {{Engineering}}},
  author = {Brunton, Steven L. and Kutz, J. Nathan},
  year = 2019,
  publisher = {Cambridge University Press},
  address = {Cambridge},
  doi = {10.1017/9781108380690},
  urldate = {2026-04-16}
}

@article{chen2002phase,
  title = {Phase-Field Models for Microstructure Evolution},
  author = {Chen, L.-Q.},
  year = 2002,
  journal = {Annual Review of Materials Research},
  volume = {32},
  pages = {113--140},
  doi = {10.1146/annurev.matsci.32.112001.132041}
}

@misc{chi2024diffusion,
  title = {Diffusion {{Policy}}: {{Visuomotor Policy Learning}} via {{Action Diffusion}}},
  shorttitle = {Diffusion {{Policy}}},
  author = {Chi, Cheng and Xu, Zhenjia and Feng, Siyuan and Cousineau, Eric and Du, Yilun and Burchfiel, Benjamin and Tedrake, Russ and Song, Shuran},
  year = 2024,
  month = mar,
  number = {arXiv:2303.04137},
  eprint = {2303.04137},
  primaryclass = {cs},
  publisher = {arXiv},
  doi = {10.48550/arXiv.2303.04137},
  urldate = {2025-04-08},
  archiveprefix = {arXiv},
  langid = {english},
  note = {Comment: An extended journal version of the original RSS2023 paper}
}

@misc{ho2020denoising,
  title = {Denoising {{Diffusion Probabilistic Models}}},
  author = {Ho, Jonathan and Jain, Ajay and Abbeel, Pieter},
  year = 2020,
  month = dec,
  number = {arXiv:2006.11239},
  eprint = {2006.11239},
  primaryclass = {cs},
  publisher = {arXiv},
  doi = {10.48550/arXiv.2006.11239},
  urldate = {2025-03-05},
  archiveprefix = {arXiv},
  langid = {english}
}

@misc{holderrieth2026introductionflowmatchingdiffusion,
      title={An Introduction to Flow Matching and Diffusion Models},
      author={Peter Holderrieth and Ezra Erives},
      year={2026},
      eprint={2506.02070},
      archivePrefix={arXiv},
      primaryClass={cs.LG},
      url={https://arxiv.org/abs/2506.02070},
}

@misc{huguet2024sequence,
  title = {Sequence-{{Augmented SE}}(3)-{{Flow Matching For Conditional Protein Backbone Generation}}},
  author = {Huguet, Guillaume and Vuckovic, James and Fatras, Kilian and {Thibodeau-Laufer}, Eric and Lemos, Pablo and Islam, Riashat and Liu, Cheng-Hao and {Rector-Brooks}, Jarrid and {Akhound-Sadegh}, Tara and Bronstein, Michael and Tong, Alexander and Bose, Avishek Joey},
  year = 2024,
  month = dec,
  number = {arXiv:2405.20313},
  eprint = {2405.20313},
  primaryclass = {cs},
  publisher = {arXiv},
  doi = {10.48550/arXiv.2405.20313},
  urldate = {2025-03-05},
  archiveprefix = {arXiv},
  langid = {english},
  note = {Comment: Presented at NeurIPS 2024}
}

@misc{jin2024pyramidal,
  title = {Pyramidal {{Flow Matching}} for {{Efficient Video Generative Modeling}}},
  author = {Jin, Yang and Sun, Zhicheng and Li, Ningyuan and Xu, Kun and Xu, Kun and Jiang, Hao and Zhuang, Nan and Huang, Quzhe and Song, Yang and Mu, Yadong and Lin, Zhouchen},
  year = 2024,
  month = oct,
  number = {arXiv:2410.05954},
  eprint = {2410.05954},
  primaryclass = {cs},
  publisher = {arXiv},
  doi = {10.48550/arXiv.2410.05954},
  urldate = {2025-03-05},
  archiveprefix = {arXiv},
  langid = {english}
}

@article{karniadakis2021physics,
  title = {Physics-Informed Machine Learning},
  author = {Karniadakis, G. E. and Kevrekidis, I. G. and Lu, L. and Perdikaris, P. and Wang, S. and Yang, L.},
  year = 2021,
  journal = {Nature Reviews Physics},
  volume = {3},
  number = {6},
  pages = {422--440},
  doi = {10.1038/s42254-021-00314-5}
}

@misc{kingmaAutoEncodingVariationalBayes2013,
  title = {Auto-{{Encoding Variational Bayes}}},
  author = {Kingma, Diederik P. and Welling, Max},
  year = 2013,
  month = dec,
  number = {arXiv:1312.6114},
  eprint = {1312.6114},
  primaryclass = {stat},
  publisher = {arXiv},
  doi = {10.48550/arXiv.1312.6114},
  urldate = {2025-05-01},
  archiveprefix = {arXiv}
}

@misc{lipman2023flow,
  title = {Flow {{Matching}} for {{Generative Modeling}}},
  author = {Lipman, Yaron and Chen, Ricky T. Q. and {Ben-Hamu}, Heli and Nickel, Maximilian and Le, Matt},
  year = 2023,
  month = feb,
  number = {arXiv:2210.02747},
  eprint = {2210.02747},
  primaryclass = {cs},
  publisher = {arXiv},
  doi = {10.48550/arXiv.2210.02747},
  urldate = {2025-02-20},
  archiveprefix = {arXiv},
  langid = {english}
}

@misc{lipman2024flow,
  title = {Flow {{Matching Guide}} and {{Code}}},
  author = {Lipman, Yaron and Havasi, Marton and Holderrieth, Peter and Shaul, Neta and Le, Matt and Karrer, Brian and Chen, Ricky T. Q. and {Lopez-Paz}, David and {Ben-Hamu}, Heli and Gat, Itai},
  year = 2024,
  month = dec,
  number = {arXiv:2412.06264},
  eprint = {2412.06264},
  primaryclass = {cs},
  publisher = {arXiv},
  doi = {10.48550/arXiv.2412.06264},
  urldate = {2025-04-08},
  archiveprefix = {arXiv},
  langid = {english}
}

@article{liTutorialsPhysicsinformedMachine2024,
  title = {Tutorials: {{Physics-informed}} Machine Learning Methods of Computing {{1D}} Phase-Field Models},
  shorttitle = {Tutorials},
  author = {Li, Wei and Fang, Ruqing and Jiao, Junning and Vassilakis, Georgios N. and Zhu, Juner},
  year = 2024,
  month = sep,
  journal = {APL Machine Learning},
  volume = {2},
  number = {3},
  pages = {031101},
  issn = {2770-9019},
  doi = {10.1063/5.0205159},
  urldate = {2025-12-22},
  langid = {english}
}

@misc{liu2022flow,
  title = {Flow {{Straight}} and {{Fast}}: {{Learning}} to {{Generate}} and {{Transfer Data}} with {{Rectified Flow}}},
  shorttitle = {Flow {{Straight}} and {{Fast}}},
  author = {Liu, Xingchao and Gong, Chengyue and Liu, Qiang},
  year = 2022,
  month = sep,
  number = {arXiv:2209.03003},
  eprint = {2209.03003},
  primaryclass = {cs},
  publisher = {arXiv},
  doi = {10.48550/arXiv.2209.03003},
  urldate = {2025-04-25},
  archiveprefix = {arXiv}
}

@article{videoworldsimulators2024,
  title={Video generation models as world simulators},
  author={Tim Brooks and Bill Peebles and Connor Holmes and Will DePue and Yufei Guo and Li Jing and David Schnurr and Joe Taylor and Troy Luhman and Eric Luhman and Clarence Ng and Ricky Wang and Aditya Ramesh},
  year={2024},
  url={https://openai.com/research/video-generation-models-as-world-simulators},
}

@article{luDeepONetLearningNonlinear2021,
  title = {{{DeepONet}}: {{Learning}} Nonlinear Operators for Identifying Differential Equations Based on the Universal Approximation Theorem of Operators},
  shorttitle = {{{DeepONet}}},
  author = {Lu, Lu and Jin, Pengzhan and Karniadakis, George Em},
  year = 2021,
  month = mar,
  journal = {Nature Machine Intelligence},
  volume = {3},
  number = {3},
  eprint = {1910.03193},
  primaryclass = {cs.LG},
  pages = {218--229},
  issn = {2522-5839},
  doi = {10.1038/s42256-021-00302-5},
  urldate = {2026-05-26},
  archiveprefix = {arXiv}
}

@misc{polyak2025movie,
  title = {Movie {{Gen}}: {{A Cast}} of {{Media Foundation Models}}},
  shorttitle = {Movie {{Gen}}},
  author = {Polyak, Adam and Zohar, Amit and Brown, Andrew and Tjandra, Andros and Sinha, Animesh and Lee, Ann and Vyas, Apoorv and Shi, Bowen and Ma, Chih-Yao and Chuang, Ching-Yao and Yan, David and Choudhary, Dhruv and Wang, Dingkang and Sethi, Geet and Pang, Guan and Ma, Haoyu and Misra, Ishan and Hou, Ji and Wang, Jialiang and Jagadeesh, Kiran and Li, Kunpeng and Zhang, Luxin and Singh, Mannat and Williamson, Mary and Le, Matt and Yu, Matthew and Singh, Mitesh Kumar and Zhang, Peizhao and Vajda, Peter and Duval, Quentin and Girdhar, Rohit and Sumbaly, Roshan and Rambhatla, Sai Saketh and Tsai, Sam and Azadi, Samaneh and Datta, Samyak and Chen, Sanyuan and Bell, Sean and Ramaswamy, Sharadh and Sheynin, Shelly and Bhattacharya, Siddharth and Motwani, Simran and Xu, Tao and Li, Tianhe and Hou, Tingbo and Hsu, Wei-Ning and Yin, Xi and Dai, Xiaoliang and Taigman, Yaniv and Luo, Yaqiao and Liu, Yen-Cheng and Wu, Yi-Chiao and Zhao, Yue and Kirstain, Yuval and He, Zecheng and He, Zijian and Pumarola, Albert and Thabet, Ali and Sanakoyeu, Artsiom and Mallya, Arun and Guo, Baishan and Araya, Boris and Kerr, Breena and Wood, Carleigh and Liu, Ce and Peng, Cen and Vengertsev, Dimitry and Schonfeld, Edgar and Blanchard, Elliot and {Juefei-Xu}, Felix and Nord, Fraylie and Liang, Jeff and Hoffman, John and Kohler, Jonas and Fire, Kaolin and Sivakumar, Karthik and Chen, Lawrence and Yu, Licheng and Gao, Luya and Georgopoulos, Markos and Moritz, Rashel and Sampson, Sara K. and Li, Shikai and Parmeggiani, Simone and Fine, Steve and Fowler, Tara and Petrovic, Vladan and Du, Yuming},
  year = 2025,
  month = feb,
  number = {arXiv:2410.13720},
  eprint = {2410.13720},
  primaryclass = {cs},
  publisher = {arXiv},
  doi = {10.48550/arXiv.2410.13720},
  urldate = {2025-04-08},
  archiveprefix = {arXiv},
  langid = {english}
}

@article{raissi2019physics,
  title = {Physics-Informed Neural Networks: {{A}} Deep Learning Framework for Solving Forward and Inverse Problems Involving Nonlinear Partial Differential Equations},
  author = {Raissi, M. and Perdikaris, P. and Karniadakis, G. E.},
  year = 2019,
  journal = {Journal of Computational Physics},
  volume = {378},
  pages = {686--707},
  doi = {10.1016/j.jcp.2018.10.045}
}

@misc{raissiPhysicsInformedDeep2017,
  title = {Physics {{Informed Deep Learning}} ({{Part I}}): {{Data-driven Solutions}} of {{Nonlinear Partial Differential Equations}}},
  shorttitle = {Physics {{Informed Deep Learning}} ({{Part I}})},
  author = {Raissi, Maziar and Perdikaris, Paris and Karniadakis, George Em},
  year = 2017,
  month = nov,
  number = {arXiv:1711.10561},
  eprint = {1711.10561},
  primaryclass = {cs},
  publisher = {arXiv},
  doi = {10.48550/arXiv.1711.10561},
  urldate = {2025-02-20},
  archiveprefix = {arXiv}
}

@misc{raissiPhysicsInformedDeep2017a,
  title = {Physics {{Informed Deep Learning}} ({{Part II}}): {{Data-driven Discovery}} of {{Nonlinear Partial Differential Equations}}},
  shorttitle = {Physics {{Informed Deep Learning}} ({{Part II}})},
  author = {Raissi, Maziar and Perdikaris, Paris and Karniadakis, George Em},
  year = 2017,
  month = nov,
  number = {arXiv:1711.10566},
  eprint = {1711.10566},
  primaryclass = {cs},
  publisher = {arXiv},
  doi = {10.48550/arXiv.1711.10566},
  urldate = {2025-04-11},
  archiveprefix = {arXiv},
  langid = {english}
}

@inproceedings{sohl2015deep,
  title = {Deep {{Unsupervised Learning}} Using {{Nonequilibrium Thermodynamics}}},
  booktitle = {Proceedings of the 32nd {{International Conference}} on {{Machine Learning}}},
  author = {{Sohl-Dickstein}, Jascha and Weiss, Eric and Maheswaranathan, Niru and Ganguli, Surya},
  year = 2015,
  month = jun,
  pages = {2256--2265},
  publisher = {PMLR},
  issn = {1938-7228},
  urldate = {2025-04-25},
  langid = {english}
}

@misc{song2021score,
  title = {Score-{{Based Generative Modeling}} through {{Stochastic Differential Equations}}},
  author = {Song, Yang and {Sohl-Dickstein}, Jascha and Kingma, Diederik P. and Kumar, Abhishek and Ermon, Stefano and Poole, Ben},
  year = 2021,
  month = feb,
  number = {arXiv:2011.13456},
  eprint = {2011.13456},
  primaryclass = {cs},
  publisher = {arXiv},
  doi = {10.48550/arXiv.2011.13456},
  urldate = {2025-04-25},
  archiveprefix = {arXiv},
  note = {Comment: ICLR 2021 (Oral)}
}

@misc{hovad2026stabilityawarefrozeneulerautoencoder,
      title={A Stability-Aware Frozen Euler Autoencoder for Physics-Informed Tracking in Continuum Mechanics (SAFE-PIT-CM)},
      author={Emil Hovad},
      year={2026},
      eprint={2603.13280},
      archivePrefix={arXiv},
      primaryClass={cs.LG},
      url={https://arxiv.org/abs/2603.13280},
}

\clearpage
\appendix
\section{Allen--Cahn data-generation solver}
\label{app:ac-solver}

The training data $p_1$ (Section~\ref{subsec:data}) consists of trajectories of the Allen--Cahn
equation (Eq.~\ref{eq:allen-cahn}) generated by a deterministic finite-difference solver. Each
trajectory is built by drawing a smooth initial condition (\S\ref{app:ac-ic}), then evolving it
forward with a backward-Euler + Newton--Raphson scheme on a tridiagonal Jacobian
(\S\S\ref{app:ac-discret}--\ref{app:ac-newton}). The solver parameters used to generate the cached
dataset are listed in \S\ref{app:ac-params}. The SAFE operator of \S\ref{subsec:safe-op}
deliberately reuses the \emph{same} spatial stencil and boundary treatment as this generator, so the
frozen forward stepper is consistent with the data it must reproduce.

\subsection{Smooth initial condition}
\label{app:ac-ic}

A single Allen--Cahn initial condition is drawn on the spatial grid $x \in [-1, 1]$ as a sum of
three terms,
\begin{equation}
  u_0(x) \;=\; a\,h_{00}(x) \;+\; b\,h_{01}(x) \;+\; (1 - x^{2})^{2}\, g(x),
  \label{eq:ac-ic}
\end{equation}
with $a, b \sim \mathcal{U}(-1, 1)$ the random boundary values and
\begin{equation}
  \begin{gathered}
    h_{00}(x) \;=\; \tfrac{1}{4}(1 - x)^{2}(2 + x), \\[3pt]
    h_{01}(x) \;=\; \tfrac{1}{4}(1 + x)^{2}(2 - x).
  \end{gathered}
  \label{eq:ac-hermite}
\end{equation}
The Hermite basis polynomials $h_{00}, h_{01}$ satisfy $h_{00}(-1) = h_{01}(+1) = 1$, $h_{00}(+1) =
h_{01}(-1) = 0$, and $h'_{00}(\pm 1) = h'_{01}(\pm 1) = 0$. The zero-derivative property at the
endpoints means any linear combination of $h_{00}$ and $h_{01}$ is Neumann-compatible by
construction, so the random boundary values $a, b$ enter $u_0$ without breaking the Neumann boundary
condition assumed by the solver.

The bulk perturbation $g(x)$ is drawn uniformly at random from three families,
\begin{equation}
  g(x) \;\in\; \bigl\{\, \sin(A x), \;\; \cos(A x), \;\; p(x{+}1) \,\bigr\},
  \label{eq:ac-bulk}
\end{equation}
where $p$ is a low-order polynomial, and the wavenumber $A$ (sinusoidal cases) or the polynomial
coefficients (polynomial case) are themselves drawn from random distributions. The bulk term is
multiplied by the envelope $(1 - x^{2})^{2}$, which vanishes together with its first derivative at
$x = \pm 1$, so $g$'s contribution preserves both the boundary value and the zero-slope condition of
the $h_{00}, h_{01}$ part. Finally, if $\max_x |u_0(x)| > 1$ the IC is rescaled to have unit
infinity norm; otherwise it is left unchanged.

The procedure yields a distribution of smooth, Neumann-compatible initial profiles spanning all
combinations of boundary values in $[-1, 1]^{2}$ and a wide range of interior shapes (high- or
low-frequency sinusoids, polynomial bumps of varying width). Drawing $n_{\mathrm{data}}$ independent
samples gives the $p_1$ dataset described in Section~\ref{subsec:data}.

\subsection{Discretisation}
\label{app:ac-discret}

Let $u_i \approx X(\tau, x_i)$ on the uniform spatial grid $x_i = -1 + i\,h$, $i=0,\ldots,N-1$ with
$h = 2/(N-1)$. The Laplacian is approximated by second-order central differences,
\begin{equation}
  \bigl[L u\bigr]_i \;=\; \frac{u_{i+1} - 2 u_i + u_{i-1}}{h^{2}}, \qquad 1 \le i \le N-2,
  \label{eq:ac-lap-interior}
\end{equation}
and the Neumann boundary conditions $\partial_x X = 0$ at $x = \pm 1$ are imposed via the
ghost-point reflection $u_{-1} = u_1$, $u_N = u_{N-2}$, which gives
\begin{equation}
  \begin{gathered}
    \bigl[L u\bigr]_0 \;=\; \frac{2(u_1 - u_0)}{h^{2}}, \\[3pt]
    \bigl[L u\bigr]_{N-1} \;=\; \frac{2(u_{N-2} - u_{N-1})}{h^{2}}.
  \end{gathered}
  \label{eq:ac-lap-bc}
\end{equation}
Time is discretised by backward Euler with step $\Delta\tau = \tau_{\mathrm{final}}/\mathrm{steps}$:
given the solution $u^{(n)}$ at time $n\,\Delta\tau$, the next state $u^{(n+1)}$ is defined
implicitly by
\begin{equation}
  \begin{split}
    F\bigl(u^{(n+1)}; u^{(n)}\bigr)_i
    \;=\;& \frac{u^{(n+1)}_i - u^{(n)}_i}{\Delta\tau}
    \;-\; \bigl[L u^{(n+1)}\bigr]_i \\
    &\;-\; \frac{u^{(n+1)}_i - \bigl(u^{(n+1)}_i\bigr)^{3}}{\varepsilon^{2}}
    \;=\; 0.
  \end{split}
  \label{eq:ac-residual}
\end{equation}

\subsection{Newton iteration and the tridiagonal Jacobian}
\label{app:ac-newton}

The nonlinear system Eq.~\ref{eq:ac-residual} is solved at each time step by Newton's method:
starting from $u^{(0)} = u^{(n)}$, iterate
\begin{equation}
  J(u^{(k)})\,\delta u \;=\; -F\bigl(u^{(k)}; u^{(n)}\bigr), \qquad u^{(k+1)} \;=\; u^{(k)} + \delta u,
  \label{eq:ac-newton}
\end{equation}
to within $\|F\|_\infty \le 10^{-3}$. The Jacobian $J_{ij} = \partial F_i / \partial u_j$ inherits
the three-point stencil of $L$ and is therefore \emph{tridiagonal}. The diagonal is uniform across
rows,
\begin{equation}
  J_{ii} \;=\; \frac{1}{\Delta\tau} \;+\; \frac{2}{h^{2}} \;-\; \frac{1 - 3 u_i^{2}}{\varepsilon^{2}},
  \qquad i = 0, \ldots, N-1,
  \label{eq:ac-jacobian-diag}
\end{equation}
the interior off-diagonals are $J_{i,i\pm 1} = -1/h^{2}$ for $1 \le i \le N-2$, and the Neumann
ghost-point reflection of Eq.~\ref{eq:ac-lap-bc} doubles the off-diagonal at the boundary rows,
\begin{equation}
  J_{0,1} \;=\; J_{N-1,N-2} \;=\; -\frac{2}{h^{2}}.
  \label{eq:ac-jacobian-bc}
\end{equation}
Each Newton update is a single banded linear solve, $O(N)$ per solve; in practice Newton converges
in a handful of iterations per time step.

\subsection{Solver parameters used to generate $p_1$}
\label{app:ac-params}

For the dataset of Section~\ref{subsec:data}: $\tau_{\mathrm{final}} = 0.1$, $\varepsilon \sim
\mathrm{Uniform}(0.05, 0.20)$ sampled per trajectory, $N = 128$, and $M = 128$ output snapshots
along $\tau$, with several implicit sub-steps taken per stored line.

The $\varepsilon \in [0.05, 0.20]$ range is the \emph{numerical-tractability} regime of the
$M{=}N{=}128$ grid (interface width $\sim$9--19 grid cells, well-resolved by second-order central
FD), not a physically-motivated cutoff. Smaller $\varepsilon$ sharpens the interface and requires
a proportionally finer spatial grid to keep the interface resolved by at least five cells;
extending SAFE to those regimes is therefore primarily a matter of grid size and compute rather
than a change of method.

\section{SIG-AI architecture and variants}
\label{app:architecture}\label{app:variants}

The five physics configurations of Table~\ref{tab:variants} are (runs $1a$--$1e$ under
v-head and $2a$--$2e$ under r-head; global run indices $1$--$10$):
\begin{itemize}\itemsep=3pt
  \item ($a$) \textbf{baseline} --- \texttt{base-v} (run $1$, $1a$) / \texttt{base-r}
  (run $6$, $2a$): plain flow-matching U-Net, trained only with
  $\mathcal{L}_{\mathrm{FM}}$; no IC head and no physics branch in the forward pass.
  \item ($b$) \textbf{loss-only} --- \texttt{v-Xhat} (run $2$, $1b$) / \texttt{r} (run
  $7$, $2b$): adds the self-consistency loss $\mathcal{L}_{\hat X_1}$ on the output
  $\hat X_1$ at training time; the forward pass is still a plain U-Net with no SAFE
  operator in-network.
  \item ($c$) \textbf{helper $+$ anchor} --- \texttt{safe-ic-v} (run $3$, $1c$) /
  \texttt{safe-ic-r} (run $8$, $2c$): the IC head emits $f_0$, the frozen SAFE operator
  rolls it into physics helper channels fused near the decoder output, and the IC anchor
  $\mathcal{L}_{\mathrm{IC}}$ ties $f_0$ to the input's first line; no roll-consistency loss.
  \item ($d$) \textbf{full stack} --- \texttt{roll-v} (run $4$, $1d$) / \texttt{roll-r}
  (run $9$, $2d$): configuration ($c$) plus $\mathcal{L}_{\hat X_1}$ on the output;
  headline configuration.
  \item ($e$) \textbf{learned trajectory} --- \texttt{latent-v} (run $5$, $1e$) /
  \texttt{latent-r} (run $10$, $2e$): a \texttt{traj\_head} on the bottleneck predicts
  the full-field trajectory $t_k^{\mathrm{learn}}$ directly (SAFE is \emph{not} called in
  the forward pass), with the latent-variant loss $\mathcal{L}_{\mathrm{learn}}$ at
  training; mutually exclusive with $\mathcal{L}_{\hat X_1}$.
\end{itemize}
The $\lambda$ columns mark which physics loss is active for each variant, and
$\mathcal{L}_{\hat X_1}$ and $\mathcal{L}_{\mathrm{learn}}$ are mutually exclusive. This
appendix expands the \S\ref{subsec:arch} overview in the same order: backbone, latent
physics, then flow-matching objective and output heads.

\subsection*{Backbone}

The backbone is a U-Net with an encoder--bottleneck--decoder skeleton and skip
connections (Fig.~\ref{fig:arch}). The encoder consumes the corrupted flow-state channel
$X_t$ and produces a stack of multi-scale feature maps. The bottleneck carries the global
conditioning: the noise level $t$ and interfacial width $\varepsilon$ are embedded with a
Fourier encoding and injected as a feature-wise affine modulation (FiLM), so the block
statistics are shifted and scaled according to how much noise must be removed and how
sharp the interface is. The decoder mirrors the encoder and, in the \texttt{base-r}
baseline (and the loss-only variants), emits the reconstructed field directly. In the
SAFE-helper variants (rows $c, d$) the decoder's top feature map is concatenated with
the three physics channels $\texttt{phys},\, u_{xx},\, u_\tau$ built by rolling the IC
head's $f_0$ through the frozen SAFE operator; in the learned-trajectory variants (row
$e$) the same three channels are concatenated, but \texttt{phys} is predicted directly
by a \texttt{traj\_head} on the bottleneck (no SAFE in the forward pass). In both
physics-active cases a small fusion head then combines the decoder features with the
physics channels to emit $\hat X_1$ (details below).

\paragraph{How the physics enters the decoder.}
Physics is fused \emph{late}: after the full decoder has produced its top feature map
$h \in \mathbb{R}^{B \times c_0 \times M \times N}$, three physics channels
$[\texttt{phys},\, u_{xx},\, u_\tau] \in \mathbb{R}^{B \times 3 \times M \times N}$ are
\emph{concatenated along the channel dimension} with $h$ --- so the fusion head sees
$c_0 + 3$ input channels --- and a small $3$-layer convolutional head
(\texttt{head}: $\mathrm{Conv2d}(c_0{+}3 \to c_0) \to \mathrm{SiLU} \to \mathrm{Conv2d}(c_0
\to c_0) \to \mathrm{SiLU} \to \mathrm{Conv2d}(c_0 \to 1)$, then $\tanh$) produces the
output. The two physics-active paths differ only in how \texttt{phys} is built:
\begin{itemize}\itemsep=1pt
  \item \emph{SAFE helper} (rows $c,\,d$): the IC head emits $f_0$ from the bottleneck,
  the frozen SAFE operator rolls it forward in simulation space into
  $\texttt{phys} = t_k^{\mathrm{sim}}$, and the derivative maps $u_{xx}, u_\tau$ are read
  from \texttt{phys} with the same stencil the generator uses.
  \item \emph{Learned latent} (row $e$): a $\mathrm{traj\_head}$ on the bottleneck
  predicts the full space--time field $\texttt{phys} = t_k^{\mathrm{learn}}$ directly;
  $u_{xx}, u_\tau$ are read from this learned $\texttt{phys}$. SAFE is \emph{not} called
  in the forward pass (only inside $\mathcal{L}_{\mathrm{learn}}$ at training).
\end{itemize}
Both paths concatenate $[\texttt{phys},\, u_{xx},\, u_\tau]$ at the same point and feed
the same fusion head. The baseline rows ($a,\,b$) skip this branch entirely, so the head
sees only $h$ ($c_0$ input channels).

Table~\ref{tab:arch} gives the full layer specification --- module groups and
trainable-parameter counts traced from the implemented model, for both \texttt{base-r}
and \texttt{roll-r}.

\begin{table*}[!ht]
\centering\small
\caption{\textbf{Architecture as a layer $\times$ model matrix.} Modules instantiated by \texttt{base-r}
and \texttt{roll-r} ($\checkmark$ present, --- absent), with trainable-parameter counts
(\texttt{base-r}\,/\,\texttt{roll-r} where they differ). Both share the U-Net backbone; \texttt{roll-r} adds
the IC head, the frozen SAFE roll, and a self-supervised roll loss (\S\ref{subsec:safe-op}). The frozen
SAFE roll ($K{=}127$, $N_{\mathrm{sub}}{=}8$) and the $\lambda(t)$ velocity rescale carry no trainable
parameters.}
\label{tab:arch}
\begin{tabular*}{\linewidth}{@{\extracolsep{\fill}}l cc r@{}}
\toprule
module & \texttt{base-r} & \texttt{roll-r} & params (\texttt{base-r}\,/\,\texttt{roll-r}) \\
\midrule
\texttt{in\_conv} (input; $1$ ch)                                    & \checkmark & \checkmark & $320$ \\
encoder $+$ bottleneck (\texttt{enc0}--\texttt{down2}, \texttt{mid}) & \checkmark & \checkmark & $2{,}382{,}016$ \\
\texttt{cond} MLP (FiLM on $t,\varepsilon$)                          & \checkmark & \checkmark & $49{,}408$ \\
IC head (\texttt{ic\_conv}: bottleneck $\to f_0$)                    & ---        & \checkmark & $0$\,/\,$49{,}409$ \\
frozen SAFE roll $\to$ \texttt{phys}, $u_{xx}$, $u_\tau$             & ---        & \checkmark & $0$ \\
decoder (\texttt{up2}--\texttt{dec0})                                & \checkmark & \checkmark & $1{,}070{,}720$ \\
fusion \texttt{head} (in-ch $c_0$\,/\,$c_0{+}3$)                     & \checkmark & \checkmark & $18{,}785$\,/\,$19{,}649$ \\
$\lambda(t){=}1/(1{-}t)$ rescale $\to v$ ($\tanh$ read-out)          & \checkmark & \checkmark & $0$ \\
\midrule
\textbf{total trainable} & $\mathbf{3{,}521{,}249}$ & $\mathbf{3{,}571{,}522}$ & \\
\bottomrule
\end{tabular*}
\end{table*}

\subsection*{Latent physics}

\paragraph{IC head and physics-helper fusion (\texttt{roll-r}).}
A small IC head (Fig.~\ref{fig:arch}) --- a lightweight projection of the bottleneck
features to a length-$N$ spatial profile --- predicts the initial condition $f_0(x)$.
The frozen SAFE operator (\S\ref{subsec:safe-op}) rolls $f_0$ into the built field
\texttt{phys} and forms the derivative maps $u_{xx} = \partial_{xx}\texttt{phys}$ and
$u_\tau = \partial_\tau\texttt{phys}$. The three physics
maps are concatenated as extra channels with the top-decoder feature map just before the final
read-out convolution, and a small fusion head (three convolutional layers) combines them with the
decoder features to emit $\hat X_1$. Because the fusion is additive-in-spirit --- the helper
channels enter alongside, not in place of, the decoder features --- the network reduces to the plain
baseline when the fusion head learns to ignore the helper channels, so \texttt{roll-r} strictly
contains \texttt{base-r} in capacity.

\paragraph{Derivative maps.}
After \texttt{phys} is built, the spatial curvature $u_{xx} = \partial_{xx}\texttt{phys}$
is read with the same padded stencil, and the temporal rate $u_\tau = \Phi_\varepsilon(\texttt{phys})
= Lu + (u-u^3)/\varepsilon^2$ is the Allen--Cahn right-hand side evaluated on \texttt{phys}.
Together with \texttt{phys} they form the physics helper channels fused into the decoder
(the ``how the field changes in space / in physical time'' maps of \S\ref{subsec:arch}).

\paragraph{Differentiability.}
The SAFE operator has no trainable parameters, but every operation (the padded 3-point Laplacian,
the polynomial reaction, and the $N_{\mathrm{sub}}$ Euler sub-steps) is differentiable, so gradients
from both $\mathcal{L}_{\mathrm{FM}}$ (through the fused output) and, for \texttt{roll-r},
$\mathcal{L}_{\hat X_1}$ (through the built field) reach the IC head and the rest of the
network.

\paragraph{SAFE operator: stability and construction details.}
\label{app:safe-op}
Further details on the SAFE operator (\S\ref{subsec:safe-op}): it implements the frozen
forward-Euler discretisation of $\partial_\tau u = \partial_{xx}u + (u-u^3)/\varepsilon^2$
with zero-flux (Neumann) boundaries, and advances one saved-line interval by
$N_{\mathrm{sub}}$ sub-steps.

\paragraph{Why an explicit stepper.}
An explicit step is a simple differentiable sequence of tensor operations that drops into
the forward pass and back-propagates automatically; an implicit step would require
differentiating through a Newton iteration and a linear solve.

\paragraph{Rolling $f_0$ over the full field.}
The forward roll (Eq.~\ref{eq:phys}) applies the single-step advance $M{-}1$ times to turn
$f_0$ into \texttt{phys}, so all $M{=}128$ lines are genuine physics ($K = M{-}1 = 127$).

\paragraph{Neumann Laplacian.} The second derivative uses the 3-point central stencil with
zero-flux (Neumann) reflection,
\begin{equation}
  \bigl[L u\bigr]_i = \frac{u_{i+1} - 2u_i + u_{i-1}}{\Delta x^2}, \quad u_{-1}{=}u_1,\ u_N{=}u_{N-2},
  \label{eq:safe-lap}
\end{equation}
and the Allen--Cahn right-hand side is $\Phi_\varepsilon(u) = L u + (u - u^3)/\varepsilon^2$.
Zero-flux boundaries are imposed by \emph{reflect} padding of the field before the stencil
($u_{-1}{=}u_1$, $u_N{=}u_{N-2}$),
which is exactly the ghost-point reflection of the data solver (Eq.~\ref{eq:ac-lap-bc}). This
makes the frozen forward operator use the identical spatial discretisation as the generator of
Appendix~\ref{app:ac-solver}.

\paragraph{Von-Neumann stability and $N_{\mathrm{sub}}$.}
The $\varepsilon \in [0.05, 0.20]$ range (Appendix~\ref{app:ac-params}) is deliberately broad
enough to expose the $1/\varepsilon^{2}$ stiffness of the reaction term --- which sets the
sub-stepping $N_{\mathrm{sub}}$ below --- while remaining tractable on a single GPU.
A von-Neumann analysis of the explicit update $u \leftarrow u + \Delta\tau\,[Lu +
(u-u^3)/\varepsilon^2]$ bounds the amplification factor by requiring
\begin{equation}
  \Delta\tau\;\Bigl(\underbrace{\tfrac{4}{\Delta x^2}}_{\text{diffusion}} + \underbrace{\tfrac{2}{\varepsilon^2}}_{\text{reaction}}\Bigr) \;<\; 2 .
  \label{eq:vn}
\end{equation}
The saved-line interval $\Delta\tau_{\mathrm{line}} = \tau_{\mathrm{final}}/(M-1)$ violates
Eq.~(\ref{eq:vn}) on the data grid, so a single line-step is unstable. The line is split into
$N_{\mathrm{sub}}$ equal sub-steps of size $h = \Delta\tau_{\mathrm{line}}/N_{\mathrm{sub}}$ and
choose the smallest $N_{\mathrm{sub}}$ that restores stability at the stiffest interfacial width
$\varepsilon_{\min}=0.05$, with a safety factor $\eta=0.9$,
\begin{equation}
  \begin{gathered}
    \Delta\tau_{\max} \;=\; \eta\,\frac{2}{\,4/\Delta x^2 + 2/\varepsilon_{\min}^2\,}, \\[3pt]
    N_{\mathrm{sub}} \;=\; \max\!\bigl(1,\ \lceil \Delta\tau_{\mathrm{line}}/\Delta\tau_{\max}\rceil\bigr).
  \end{gathered}
  \label{eq:nsub}
\end{equation}
On the SIG-AI grid ($\Delta x = 2/127$) this gives $N_{\mathrm{sub}} = 8$. As a sanity check,
advancing a real Allen--Cahn data line by one line under Eq.~(\ref{eq:nsub}) matches the next stored
line to $\sim\!10^{-7}$, confirming both the stability choice and the consistency with the data
solver.

\subsection*{Flow-matching objective and output heads}

\paragraph{Reparameterisation: training objective and inference.}
\label{app:reparam-equiv}
This appendix spells out the training objective used by the reparameterisation and how it
relates to the velocity-form flow-matching loss, and describes the $N{=}20$-step Euler
integration used at inference.

\paragraph{Velocity head (v).}
The network emits $v$ directly (the standard flow-matching head). When $\mathcal{L}_{\hat X_1}$
(Table~\ref{tab:variants}, \S\ref{subsec:variants}) is active, the reparam layer produces
$\hat X_1$ via Eq.~(\ref{eq:inv-reparam}), adding no learnable parameters.
$\mathcal{L}_{\hat X_1}$ then rolls $\hat X_1$'s first row $K$ steps through the frozen SAFE
operator --- \emph{in simulation space, not along the generation ODE} --- and matches that
rollout against $\hat X_1$'s own later rows.

\paragraph{Reparam head (r).}
The network emits a $\tanh$-bounded clean-field estimate $\hat X_1(X_t, t, \varepsilon) \in [-1,1]$
\cite{lipman2024flow, ho2020denoising}, matching the physical range of the Allen--Cahn phases
$\pm 1$. The velocity follows from the inverse of Eq.~\eqref{eq:inv-reparam},
\begin{equation}
  v \;=\; \lambda(t)\,\bigl(\hat X_1 - X_t\bigr), \qquad \lambda(t) \;=\; \frac{1}{1-t},
  \label{eq:reparam}
\end{equation}
which is the $\sigma_{\min}{=}0$ conditional optimal-transport velocity of Lipman et
al.~\cite{lipman2023flow}. The denominator is floored at $1-t \ge 0.05$ for numerical stability
near $t{=}1$.

\paragraph{Training objective.} The reparameterisation uses a time-dependent floor
$q(t) = \max(1-t,\,0.05)$. Writing the velocity derived from the predicted endpoint as
$v_r = (\hat X_1 - X_t)/q(t)$, the training objective is
\begin{equation}
  \mathcal{L}_{\mathrm{FM}}(\theta) \;=\; \mathbb{E}_{t,\,X_0,\,X_1}\,\mathrm{MSE}\bigl(v_r,\, X_1 - X_0\bigr),
  \label{eq:fm-impl}
\end{equation}
with the implied clean-endpoint reconstructed at training time as $X_t + q(t)v$ for
velocity-head variants. In the unfloored regime $q(t)=1-t$, the interpolation
Eq.~\eqref{eq:corrupt} gives $X_1-X_t=(1-t)(X_1-X_0)$, so the velocity residual rewrites
exactly as a $(1-t)^{-2}$-weighted endpoint residual,
\begin{equation}
  \mathcal{L}_{\mathrm{FM}}(\theta) \;=\; \mathbb{E}_{t,\,X_0,\,X_1}\,(1-t)^{-2}\,\mathrm{MSE}\bigl(\hat X_1,\, X_1\bigr)
  \quad \text{(unfloored)}.
  \label{eq:fm-endpoint}
\end{equation}
For $t > 0.95$ the floor binds, the velocity and endpoint residuals no longer satisfy
Eq.~\eqref{eq:fm-endpoint}, and the implemented objective (Eq.~\ref{eq:fm-impl}) is the
quantity actually minimised.

\paragraph{Inference.} The flow ODE is integrated from noise with $N{=}20$ uniform Euler
steps ($\Delta t = 1/N$): at step times $s \in \{0, \Delta t, \dots, 1-\Delta t\}$, each
step predicts $\hat X_1$ (reparam head) or $v$ (velocity head), forms the missing quantity
through the reparam layer (Eq.~\ref{eq:reparam} or Eq.~\ref{eq:inv-reparam}), and
advances $X \leftarrow X + \Delta t\, v$.

\begin{algorithm*}[t]
\caption{SIG-AI forward pass (see Fig.~\ref{fig:arch} and Table~\ref{tab:variants}). Two
switches select the variant: (A) the physics branch (\textsc{SafeHelper} on rows $c, d$;
\textsc{TrajHead} on row $e$; skipped on rows $a, b$) and (B) the output head (v-head on
rows $1a$--$1e$; r-head on rows $2a$--$2e$). \textsc{Enc}/\textsc{Dec} are the shared
U-Net backbone (encoder $\to$ bottleneck $\to$ decoder, Fig.~\ref{fig:arch});
\textsc{SafeRoll} is the frozen operator (Eq.~\ref{eq:phys}); $\Phi_\varepsilon$ is the
Allen--Cahn right-hand side.}
\label{alg:forward}
{\small
\begin{tabbing}
\hspace{1.8em}\=\hspace{1.8em}\=\kill
\textbf{input:} noisy field $X_t$, flow-time $t$, interfacial width $\varepsilon$ \\
$\mathbf{w} \leftarrow \textsc{Cond}(t,\varepsilon)$ \qquad {\itshape // conditioning vector (Fourier $+$ FiLM)} \\
$b,\ \mathrm{skips} \leftarrow \textsc{Enc}(X_t, \mathbf{w})$ \qquad {\itshape // $b$: bottleneck feature map} \\
$\mathrm{top} \leftarrow \textsc{Dec}(b, \mathrm{skips}, \mathbf{w})$; \quad $\mathrm{feats} \leftarrow [\,\mathrm{top}\,]$ \\
\textbf{if} physics is active (rows $c,\,d,\,e$): \\
\> \textbf{if} SAFE helper (rows $c,\,d$ of Table~\ref{tab:variants}): \\
\> \> $f_0 \leftarrow \tanh\big(\textsc{ICHead}(b)\big)$ \qquad {\itshape // IC head of Fig.~\ref{fig:arch}: first line from the bottleneck} \\
\> \> $\texttt{phys} \leftarrow \textsc{SafeRoll}(f_0, \varepsilon, K)$ \qquad {\itshape // SAFE op. of Fig.~\ref{fig:arch}: phys $= t_k^{\mathrm{sim}}$, $K{=}M{-}1{=}127$} \\
\> \textbf{else if} learned trajectory (row $e$ of Table~\ref{tab:variants}): \\
\> \> $\texttt{phys} \leftarrow \tanh\big(\textsc{TrajHead}(b)\big)$ \qquad {\itshape // traj head of Fig.~\ref{fig:arch}: phys $= t_k^{\mathrm{learn}}$} \\
\> $u_{xx} \leftarrow \mathrm{asinh}(\partial_{xx}\texttt{phys})$; \quad $u_\tau \leftarrow \mathrm{asinh}\big(\Phi_\varepsilon(\texttt{phys})\big)$ \\
\> $\mathrm{feats} \mathrel{+{=}} [\,\texttt{phys},\, u_{xx},\, u_\tau\,]$ \\
$\mathrm{out} \leftarrow \textsc{Head}(\mathrm{cat}(\mathrm{feats}))$ \\
\textbf{if} v-head (rows $1a$--$1e$): \\
\> $v \leftarrow \mathrm{out}$ \qquad {\itshape // emit velocity directly} \\
\> \textbf{if} $\mathcal{L}_{\hat X_1}$ active (rows $1b,\,1d$): $\;\hat X_1 \leftarrow X_t + (1-t)\,v$ \qquad {\itshape // reparam} \\
\textbf{else} r-head (rows $2a$--$2e$): \\
\> $\hat X_1 \leftarrow \tanh(\mathrm{out})$ \qquad {\itshape // emit clean-field endpoint directly} \\
\> $v \leftarrow (\hat X_1 - X_t)/(1-t)$ \qquad {\itshape // derive $v$ for $\mathcal{L}_{\mathrm{FM}}$} \\
\textbf{return} output of the active head
\end{tabbing}}
\end{algorithm*}

\medskip\noindent\textbf{Per-model schematics.} \texttt{base-r} and \texttt{roll-r} share the backbone
above and differ only in whether the frozen SAFE operator and its self-supervised physics loss are
attached (green blocks are frozen physics with \emph{no} trainable parameters).

\tikzset{
  vbox/.style={draw, rounded corners, align=center, inner sep=2.5pt, minimum height=8mm, minimum
  width=13mm, font=\footnotesize},
  vblock/.style={vbox, fill=blue!8},
  vbn/.style={vbox, fill=orange!22},
  vphys/.style={vbox, fill=green!12},
  vio/.style={vbox, fill=black!5, minimum width=10mm},
  vls/.style={vbox, fill=green!22, minimum width=11mm},
  varr/.style={->, >=Stealth},
}

\subsubsection*{Plain flow-matching U-Net (\texttt{base-r})}\label{app:v-base}
\begin{figure}[h]\centering
\resizebox{\linewidth}{!}{%
\begin{tikzpicture}
  \node[vio] (xt) {$X_t$};
  \node[vblock, right=5mm of xt] (enc) {Encoder};
  \node[vbn, right=5mm of enc] (bn) {Bottleneck\\[1pt]\scriptsize FiLM $(t,\varepsilon)$};
  \node[vblock, right=5mm of bn] (dec) {Decoder};
  \node[vio, right=5mm of dec] (out) {$\hat X_1$};
  \node[vls, right=5mm of out] (l) {$\mathcal{L}_{\mathrm{FM}}$};
  \draw[varr] (xt)--(enc); \draw[varr] (enc)--(bn); \draw[varr] (bn)--(dec); \draw[varr] (dec)--(out); \draw[varr] (out)--(l);
\end{tikzpicture}}
\caption{\texttt{base-r}: plain flow-matching U-Net, no physics.}
\label{fig:v-base}
\end{figure}
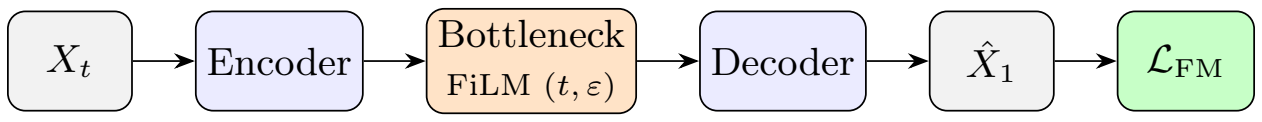

No IC head and no physics: the decoder emits $\hat X_1$ directly, trained only by
$\mathcal{L}_{\mathrm{FM}}$ (Fig.~\ref{fig:v-base}).

\subsubsection*{Self-supervised roll-out loss (\texttt{roll-r})}\label{app:v-roll}
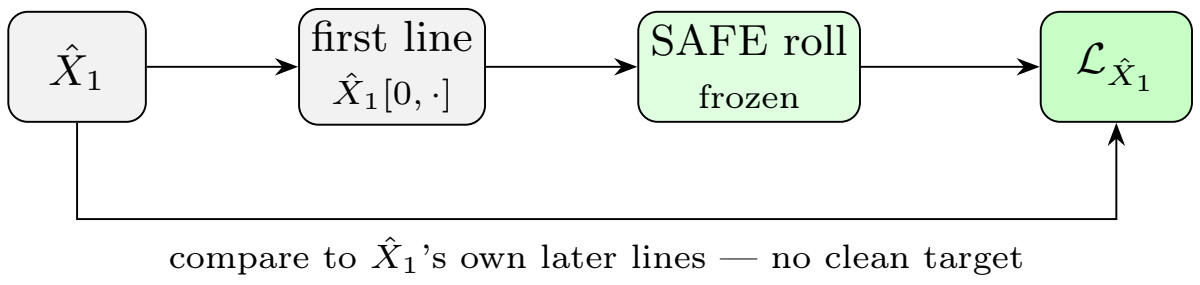
\begin{figure}[h]\centering
\resizebox{0.95\linewidth}{!}{%
\begin{tikzpicture}
  \node[vio] (out) {$\hat X_1$};
  \node[vio, right=11mm of out] (fl) {first line\\[1pt]\scriptsize $\hat X_1[0,\cdot]$};
  \node[vphys, right=11mm of fl] (roll) {SAFE roll\\[1pt]\scriptsize frozen};
  \node[vls, right=13mm of roll] (l) {$\mathcal{L}_{\hat X_1}$};
  \draw[varr] (out) -- (fl);
  \draw[varr] (fl) -- (roll);
  \draw[varr] (roll) -- (l);
  \draw[varr] (out.south) -- ++(0,-7mm) -| (l.south)
        node[pos=0.25,below,font=\scriptsize]{compare to $\hat X_1$'s own later lines --- no clean target};
\end{tikzpicture}}
\caption{\texttt{roll-r} \emph{(added on top of the SIG-AI physics architecture).} The output's own
first line is rolled forward by the frozen operator and matched to the output's later lines:
$\mathcal{L}_{\hat X_1}=\lVert\mathrm{SAFEroll}(\hat X_1[0,\cdot])-\hat X_1\rVert_2^2$ ---
self-supervised, no clean-field target. Backbone and shared physics: Fig.~\ref{fig:arch},
Table~\ref{tab:arch}.}
\label{fig:v-roll}
\end{figure}

Adds $\mathcal{L}_{\hat X_1}=\lVert\mathrm{SAFEroll}(\hat X_1[0,\cdot])-\hat X_1\rVert_2^2$:
the output's own first line is advanced by the frozen operator and required to reproduce the
output's later lines (no clean target; Fig.~\ref{fig:v-roll}).

\section{N1 self-test: separating physics from noise}
\label{app:n1-selftest}

N1 is anchored with an empirical reference on real trajectories $X$ from the test split.
\emph{Reproduction (rollout MSE):} rolling $X$'s own first line forward with
$\mathrm{N1roll}$ reproduces $X$ to $\mathcal{N}_1 \approx 3\times 10^{-6}$. This
value is treated as an empirical reference; the data generator and N1 use different stopping criteria
(residual-norm $10^{-3}$ for the data solver, Newton-update $10^{-9}$ for $\mathrm{N1roll}$)
and slightly different output sampling. \emph{Rejection (pointwise residual):} evaluating
the one-step pointwise backward-Euler residual (a separate diagnostic from the rollout
mismatch above) on $\tanh(\mathcal{N}(0,I))$ noise gives values $\sim\!10^{8}\times$ larger
than on data, so the residual cleanly separates real trajectories from random fields.
One-off diagnostic, not part of training or evaluation.

\section{Training details}
\label{app:sweep-configs}

All ten variants of Table~\ref{tab:variants} share one training setup; they differ only
in which physics components (IC head, frozen SAFE roll, traj head) are active in the
forward pass and which losses are turned on (per-variant $\lambda$ weights in
Table~\ref{tab:variants}). Common to all variants: the U-Net backbone of
Appendix~\ref{app:architecture}, the flow-matching corruption of \S\ref{subsec:corrupt},
$\mathcal{L}_{\mathrm{FM}}$ as the primary generative objective
($\lambda_{\mathrm{FM}}{=}1$ throughout), and the held-out pools of
Table~\ref{tab:data-gen}. Each variant is trained from random initialisation with Adam
(learning rate $2\times10^{-4}$, batch size $16$) for $20$ epochs, with gradients clipped
to norm $1.0$ and the $(1{-}t)$ velocity denominator floored at $0.05$; the
checkpoint from the epoch with the lowest validation flow-matching loss is kept (typically
$13$--$19$ across seeds and variants; all $20$ epochs are run and the best-validation
epoch, not the last, is kept). To make this signal comparable across epochs, each
validation pass is run under a \emph{fixed} noise seed --- re-set to the same value every
epoch, with the training RNG saved beforehand and restored afterwards --- so the
validation corruption (the Gaussian draw $X_0$ and the flow-times $t$) is identical at
every epoch and the validation loss reflects the model rather than resampling jitter.
Every variant is trained on the same $20$ seeds; because the physics-active variants add
an IC head (rows $c, d$) or a traj head (row $e$), their weight tensors differ from the
plain-U-Net baselines (rows $a, b$), so the seed-matched paired test blocks on the shared
seed rather than on identical initial weights.

\paragraph{Physics losses and the frozen SAFE roll.}
Per Table~\ref{tab:variants}, $\mathcal{L}_{\hat X_1}$ (Eq.~\ref{eq:safe-loss}) is active
on rows $b, d$ at weight $\lambda_{\hat X_1}{=}1$; $\mathcal{L}_{\mathrm{learn}}$
(Eq.~\ref{eq:latent-loss}) is active on row $e$ at weight
$\lambda_{\mathrm{learn}}{=}1$ (mutually exclusive with $\mathcal{L}_{\hat X_1}$); the IC
anchor $\mathcal{L}_{\mathrm{IC}}$ (Eq.~\ref{eq:ic}) is active on rows $c, d$ at weight
$\lambda_{\mathrm{IC}}{=}0.1$. On the SAFE-helper variants (rows $c, d$) the frozen
operator evolves the \emph{full} field --- all $K = M{-}1 = 127$ lines from the predicted
first line --- and the same roll is used at both training and generation.
\S\ref{subsec:gen} shows that this full-field roll trades a large gain in physical
consistency against a small decline in distributional realism. The wall-clock cost of
the SAFE roll at training time is ignored, assuming reasonable compute resources are
available for training in many problems, since the metric that matters for a deployed
generator is inference speed, which is reported per variant in Table~\ref{tab:gen}.

\section{Statistical reporting and the seed-matched paired test}
\label{app:paired}

\paragraph{Reporting and confidence intervals.}
Every table entry is the mean $\bar x = \tfrac{1}{n}\sum_i x_i$ over $n$ replicate seeds, and the
value after $\pm$ is the \emph{sample standard deviation} $s = \sqrt{\tfrac{1}{n-1}\sum_i (x_i-\bar
x)^2}$ --- the spread across seeds, \emph{not} a standard error or margin of error. The standard
error of the mean is $s/\sqrt{n}$, and a $95\%$ confidence interval is $\bar x \pm t^*_{n-1}\,
s/\sqrt{n}$ with Student's $t^*_9 = 2.26$ at $n{=}10$ and $t^*_{19} = 2.09$ at the target $n{=}20$.

\paragraph{Why paired.}
Each variant-vs-\texttt{base-v} contrast is established with a seed-matched \emph{paired}
test rather than an unpaired one. Runs are paired by training seed; different architectures
need not have identical initial weights, so inference uses one paired metric difference
per seed. Pairing controls for variation shared across paired runs, giving a stronger test
at the same number of runs.

\paragraph{Protocol.} Each cell is trained on the \emph{same} shared seeds, and the pairing joins on
the \emph{training seed} (not the replicate index). For each seed $i$ the per-seed difference is
$d_i = \mu(\texttt{variant}_i) - \mu(\texttt{base-v}_i)$ for a metric $\mu$ (the flow-matching loss or
the generation-N1); the paired statistic is Eq.~\ref{eq:paired-t} on $n-1$ degrees of freedom,
computed separately for each metric. A negative $\bar d$ means the variant improves on
\texttt{base-v}.

\end{document}